\pdfoutput=1
\documentclass{article}

\usepackage{arxiv}
\usepackage[utf8]{inputenc}
\usepackage[T1]{fontenc}
\usepackage{hyperref}
\usepackage{url}
\usepackage{booktabs}
\usepackage{array}
\usepackage{amsmath}
\usepackage{amssymb}
\usepackage{amsfonts}
\usepackage{mathtools}
\usepackage{amsthm}
\usepackage{nicefrac}
\usepackage{microtype}
\usepackage{graphicx}
\usepackage{pifont}
\usepackage{subcaption}
\usepackage{natbib}
\usepackage[capitalize,noabbrev]{cleveref}

\theoremstyle{plain}
\newtheorem{theorem}{Theorem}[section]
\newtheorem{proposition}[theorem]{Proposition}

\newtheorem{corollary}[theorem]{Corollary}
\theoremstyle{definition}

\theoremstyle{remark}

\DeclareMathOperator{\rowspace}{rowspace}
\DeclareMathOperator{\spanop}{span}
\DeclareMathOperator{\sg}{sg}
\newcolumntype{C}[1]{>{\centering\arraybackslash}p{#1}}

\title{STOP: Sparse Task-Orthogonal Projections\\for Controlled Sharing in Multi-Task Recommendation}

\author{
  Yiming Che\thanks{Corresponding author.} \\
  Walmart Global Tech \\
  Bentonville, AR, USA \\
  \texttt{yiming.che@walmart.com} \\
  \And
  Rajdeep Arora \\
  Walmart Global Tech \\
  Sunnyvale, CA, USA \\
  \texttt{Rajdeep.Arora@walmart.com} \\
  \And
  Omid Memarrast \\
  Walmart Global Tech \\
  Sunnyvale, CA, USA \\
  \texttt{Omid.Memarrast@walmart.com} \\
  \AND
  Ali Yaqoob \\
  Walmart Global Tech \\
  Sunnyvale, CA, USA \\
  \texttt{Aliarsalan.Yaqoob@walmart.com} \\
  \And
  Sinduja Subramaniam \\
  Walmart Global Tech \\
  Sunnyvale, CA, USA \\
  \texttt{Sinduja.Subramaniam@walmart.com} \\
  \And
  Evren Korpeoglu \\
  Walmart Global Tech \\
  Sunnyvale, CA, USA \\
  \texttt{EKorpeoglu@walmart.com} \\
}

\date{}

\renewcommand{\shorttitle}{STOP: Sparse Task-Orthogonal Projections for Controlled Sharing}

\hypersetup{
pdftitle={STOP: Sparse Task-Orthogonal Projections for Controlled Sharing in Multi-Task Recommendation},
pdfauthor={Yiming Che, Rajdeep Arora, Omid Memarrast, Ali Yaqoob, Sinduja Subramaniam, Evren Korpeoglu},
pdfkeywords={Multi-Task Learning, Controlled Sharing, Recommender Systems, Mixture of Experts, Orthogonal Projection, Sparsemax},
}

\begin{document}
\maketitle

\begin{abstract}
Multi-task recommenders share parameters so that sparse tasks can borrow strength from dense ones. Progressive Layered Extraction (PLE) and its single-level form, Customized Gate Control (CGC), are widely used in industrial recommenders but leave two routes of interference uncontrolled. Every task reads the embeddings through unconstrained maps, so task gradients can conflict anywhere on them. Softmax gates give every shared expert a strictly positive weight, so every task, including the dense ones with their large gradients, keeps training all shared experts. STEM controls the first route with per-task embedding tables, which multiply the parameters, and leaves the second open. We propose STOP (Sparse Task-Orthogonal Projections), a variant of CGC that controls both routes with one embedding table and 0.1--0.7\% more parameters. A single learned orthonormal basis splits each task input into a shared and a private subspace, and a stop-gradient lets the shared experts write only to the shared subspace, so per-sample gradients on the embeddings can conflict only within this subspace of tunable rank. We show that, through the task branches, this holds for all gradients the tasks send back if and only if their views are orthogonal outside the shared subspace. Sparsemax gates let a task opt out of the shared experts exactly. On KuaiRand-1K, STOP improves the mean AUC of CGC by 0.89 points, mostly on the two rarest tasks, whereas a second PLE level gains 0.55 points with 18\% more parameters. There, sparse gating lets the dense tasks leave the shared experts to the sparse ones and raises the AUC of the three rarest tasks by 0.40--1.78 points. STOP also improves on CGC on QK-Video, where a second level does not help, matches it on an industrial dataset, and matches or exceeds STEM in mean AUC on all three datasets with 15--34\% of its parameters.
\end{abstract}


\section{Introduction}
\label{sec:introduction}

Multi-task learning (MTL) is standard practice in recommendation, where a single model predicts clicks, conversions, dwell time, and downstream value from shared features \citep{tang2020progressive,ma2018modeling,su2024stem}. Joint training lets sparse tasks borrow strength from dense ones. It can also induce negative transfer: task gradients compete on shared parameters, and improving one task degrades another, a pattern known as the seesaw phenomenon \citep{tang2020progressive}. Both effects travel through the same shared parameters, so the question is how to control sharing. Progressive Layered Extraction (PLE) \citep{tang2020progressive} does so by separating shared experts from task-specific experts in several stacked levels. With a single level, PLE reduces to Customized Gate Control (CGC). Both are widely used in industry: PLE was deployed in the video recommender of Tencent \citep{tang2020progressive}, and Kuaishou calls shared and task-specific experts with per-task gates a widely used multi-task framework and serves its own variant to 400 million daily active users \citep{wang2025home}.

Separating experts, however, leaves two routes between tasks uncontrolled in a PLE block. First, the task gate and every task expert read the block representation through independent, full-rank maps. Nothing constrains which input directions a task uses, so the gradients of different tasks can meet anywhere on the embedding tables, and their overlap is left to training. Second, the task gate is a softmax over shared and task experts. Because every weight is strictly positive, $\partial L_t/\partial \theta_{s,k}$ is generically non-zero for every shared expert $k$ and every task $t$, and a task can down-weight the shared experts but never detach from them.

STEM \citep{su2024stem} recently controlled the first route by duplication, giving every task its own embedding table in addition to a shared one. This separation is expensive. Embedding tables hold most of the parameters of a recommendation model, and STEM keeps $T{+}1$ of them, so its size grows linearly with the number of tasks. On KuaiRand-1K, with seven tasks, STEM has about $6.6\times$ as many parameters as CGC (Table~\ref{tab:main-kuai}). During training, every table also carries its gradient and, with dense Adam, two moment estimates, so each added table can cost up to four times its own size in accelerator memory. Row-wise optimizers, which keep one state value per embedding row, reduce this overhead. At serving time, all $T{+}1$ tables must be kept in memory on every replica or in a parameter server, and each request reads $T{+}1$ embedding rows per field, which raises memory cost and the cost of refreshing the model. We argue these costs from parameter counts and do not measure them. STEM also leaves the second route open, because its softmax gate keeps every task attached to the shared experts.

Our model, STOP (Sparse Task-Orthogonal Projections), controls both routes inside CGC, with a single embedding table and a fixed input dimension. Its first component, \emph{orthogonal task subspaces}, lets each task branch read $x_t=(P_{\mathrm{sh}}+P_t^{\mathrm{p}})c$, where $P_{\mathrm{sh}}$ projects onto a shared subspace of rank $r_s$ and $P_t^{\mathrm{p}}$ onto a private one, all mutually orthogonal because they derive from a single orthonormalization. The shared experts still read the full input $c$, but a stop-gradient on its component outside the shared subspace lets them write to the embeddings only through $P_{\mathrm{sh}}$. Whichever gate is used, the per-sample conflict between the gradients that training applies to the embedding tables is thus confined to the shared subspace (Corollary~\ref{cor:total}). The projection adds no capacity (Proposition~\ref{prop:rank-equiv}). Its value lies in the gradient geometry: for linear task views, the gradients of two tasks on the shared input can interact only within a subspace $\mathcal{S}$, whatever the tasks send back, if and only if the views are orthogonal outside $\mathcal{S}$ (Proposition~\ref{prop:ortho}). The second component, \emph{sparse gating}, replaces the softmax task gate with sparsemax \citep{martins2016sparsemax}, so that a task can assign exactly zero weight to every shared expert on a given sample. We use it by default and, since its benefit depends on the tasks (Section~\ref{subsec:gating}), also report STOP with softmax gates (STOP-Soft). The guarantee concerns what each task writes to the embeddings, not what it reads (the shared experts still read every private coordinate), and it holds for the applied rather than the exact gradient. The separation is exact per sample and largely survives in mini-batch gradients (Sections~\ref{subsec:ablation} and~\ref{sec:limitations}). In deeper blocks, the Jacobian $J$ of the block input with respect to the upstream parameters induces a parameter-space metric $M=JJ^\top$ that representation-level separation cannot remove (Section~\ref{subsec:limits}), so these results favor a single STOP block and leave the deeper parameters to gradient-level methods, which we do not evaluate.

In our experiments, STOP improves on CGC on the public datasets at almost the same parameter cost and reaches the accuracy of duplicated embedding tables with a fraction of their parameters. On KuaiRand-1K, it improves the mean area under the ROC curve (AUC) of CGC by 0.89 points with 0.4\% more parameters, whereas a second PLE level gains 0.55 points with 18\% more parameters. Most of the gain of STOP is on the two rarest tasks, hate and forward (0.17\% and 0.08\% positives), and without them STOP improves on CGC by 0.32 points. With 15--34\% of the parameters of STEM, STOP is 0.24 points above it on KuaiRand-1K, about one standard deviation over seeds, and within 0.01 points of its mean AUC on QK-Video, with a mean average precision (AP) 0.12 points higher. On an industrial e-commerce dataset from Walmart, STOP matches CGC and is ahead of STEM on seven of eight metrics. On KuaiRand-1K, STOP is also the only multi-task model not below the seven single-task models in mean AUC and mean AP, with less than a fifth of their parameters, although each single-task model has only the architecture of a task tower.

In ablations on KuaiRand-1K, the accuracy gain comes from the task-orthogonal projections combined with sparse gating, each of which improves on CGC, and a reduced input alone does not reproduce it. Gradient cuts on KuaiRand-1K are consistent with sparse gating helping by protecting the shared experts from the gradients of the dense tasks, not by transferring information from them. There, sparse gating lets the dense tasks leave the shared experts to the sparse tasks. On QK-Video, whose dense task relies on the shared experts, sparse gating has no measurable effect. On KuaiRand-1K, the mean AUC peaks at $r_s=20$ among the tested shared ranks and stays above CGC at every tested $r_s$, although the sweep also changes the private ranks.

Our contributions are as follows.
\begin{itemize}
\item We propose STOP, which controls cross-task sharing in CGC through orthogonal task subspaces and a stop-gradient on the shared-expert input, using a single embedding table and a fixed input dimension. By default, its task gates are sparsemax gates, which let a task opt out of the shared experts exactly, and we also evaluate softmax gates.
\item We give a gradient-level analysis of PLE that locates its conflict sites and identifies a leak through the shared experts, which a stop-gradient closes without changing what they read. Through elementary design results, we show that orthogonality of the task views outside a shared subspace is necessary and sufficient, for all gradients that the tasks send back, for their private-route gradients to interact only within it.
\item We find that STOP, with about as many parameters as CGC, improves the mean AUC of CGC on KuaiRand-1K and QK-Video, matches CGC on the industrial dataset, and matches or exceeds the mean AUC of STEM with 15--34\% of its parameters. Ablations on KuaiRand-1K attribute the accuracy gain to the task-orthogonal projections combined with sparse gating; a reduced input alone does not reproduce it. Gradient cuts on KuaiRand-1K are consistent with sparse gating helping by protecting the shared experts from the gradients of the dense tasks. The task-orthogonal projections are thus the source of gain common to both public datasets: STOP-Soft, with softmax gates, still improves on CGC on both, and sparse gating raises the mean AUC further on KuaiRand-1K but not on QK-Video.
\end{itemize}

\section{Related Work}
\label{sec:related}

\paragraph{Architectural sharing.} Shared-Bottom \citep{caruana1997multitask} shares the lower layers among all tasks, Cross-Stitch \citep{misra2016cross} and Sluice networks \citep{ruder2017sluice} combine parallel task towers, MMoE \citep{ma2018modeling} gates a shared expert pool for each task, and PLE \citep{tang2020progressive}, whose single level is CGC, separates shared from task-specific experts. AdaTT \citep{li2023adatt}, DTRN \citep{liu2023dtrn}, AdaShare \citep{sun2020adashare}, and Learning to Branch \citep{guo2020learning} refine which experts, representations, or layers are shared, STAR \citep{sheng2021one} and PEPNet \citep{chang2023pepnet} condition parameters on the domain or the user, and ESMM \citep{ma2018entire} and AITM \citep{xi2021modeling} exploit the conversion funnel. STOP operates inside a single CGC level and can be combined with these designs. HoME \citep{wang2025home} treats shared experts that serve only some tasks, and sparse tasks that neglect their own experts, as problems, and \citet{zhao2019recommending} found that gate polarization harmed a production MMoE. Our routing analysis finds the two patterns that HoME describes in STOP on KuaiRand-1K (Table~\ref{tab:zero}), but we do not test whether they cost accuracy.

\paragraph{Task-specific embeddings.} Expert-level specificity, as in PLE, leaves the embedding tables shared by all tasks. STEM \citep{su2024stem} learns $T{+}1$ tables, a shared one for the shared experts and one for the experts of each task, and its all-forward, task-specific-backward gate lets every tower read all experts while a stop-gradient keeps each task from updating the experts of other tasks. Its ablations attribute the gain to the task tables and this stop-gradient. Multi-embedding designs \citep{guo2024embedding,pan2024ads} also learn several tables per feature, against embedding collapse and task entanglement. Our analysis gives a gradient-level account of the STEM ablations: disjoint tables remove the private-route interference of Proposition~\ref{prop:ortho}, and routing the shared table only to the shared experts corresponds to shared experts that read $P_{\mathrm{sh}}c$ (Section~\ref{subsec:subspaces}). STOP applies the principle of the STEM gate, full read access with a restricted gradient, to the shared experts, which read all of $c$ but write only to the shared subspace. Unlike STEM, it separates subspaces of one input rather than parameter sets, trading the row-by-row separation of disjoint tables for a fixed embedding budget: its separation is exact per sample and largely survives in mini-batches (Sections~\ref{subsec:ablation} and~\ref{sec:limitations}). It also lets a task opt out of the shared experts exactly, whereas the softmax gate of STEM keeps every task attached to them.

\paragraph{Gradient-level methods.} PCGrad \citep{yu2020gradient}, GradNorm \citep{chen2018gradnorm}, GradDrop \citep{chen2020just}, CAGrad \citep{liu2021conflict}, Nash-MTL \citep{navon2022multi}, Aligned-MTL \citep{senushkin2023independent}, and FAMO \citep{liu2023famo} manipulate or balance task gradients on shared parameters, MetaBalance \citep{he2022metabalance} and AdaTask \citep{yang2023adatask} rescale them for recommendation, and well-tuned unitary scalarization often matches these methods \citep{kurin2022defense,xin2022current}. TAG \citep{fifty2021efficiently} groups tasks by their estimated affinity. Closer to STOP, RotoGrad \citep{javaloy2022rotograd} rotates the shared representation of each task to align their gradients, Recon \citep{shi2023recon} turns frequently conflicting shared layers into task-specific ones, and CORE-MTL \citep{wu2026core} factorizes the shared representation into a semantic and a residual stream. Because they act on the parameter-space conflict of Eq.~\eqref{eq:conflict} itself, these methods could complement STOP (Section~\ref{subsec:limits}), but we do not evaluate them.

\paragraph{Shared, private, and orthogonal subspaces.} Domain Separation Networks \citep{bousmalis2016domain} and adversarial MTL \citep{liu2017adversarial} split a representation into shared and private parts with a soft orthogonality penalty. In continual learning, OGD \citep{farajtabar2020orthogonal} and GPM \citep{saha2021gradient} project the gradient of a new task onto the orthogonal complement of the subspaces of earlier tasks, and O-LoRA \citep{wang2023orthogonal} learns each new task in an orthogonal low-rank subspace. In fine-tuning, OFT \citep{qiu2023controlling} adapts a pretrained model through orthogonal transformations of its weights. STOP instead enforces orthogonality by construction, for tasks trained concurrently inside a routing architecture.

\paragraph{Low-rank structure and sparse gates.} A projection followed by affine maps is a low-rank bottleneck as in LoRA \citep{hu2022lora}, and VeRA \citep{kopiczko2024vera} ties projections across modules; the tied maps $W_tW_t^\top$ of our ablation are such a bottleneck without orthogonality. Sparse gates include sparsemax \citep{martins2016sparsemax}, entmax \citep{peters2019sparse}, and $L_0$ gating \citep{louizos2018learning}. In mixtures of experts, top-$k$ gating \citep{shazeer2017outrageously} activates few experts for efficiency, DSelect-$k$ \citep{hazimeh2021dselect} learns a sparse selection of experts for each task, and SNR \citep{ma2019snr} already lets a task disconnect from shared sub-networks exactly. We use sparsemax task gates inside CGC for an exact opt-out from the shared experts and analyze when it helps.

\section{Preliminaries}
\label{sec:background}

\subsection{Problem Setup}
\label{subsec:setup}
Each sample consists of $F$ categorical fields, a vector $z\in\mathbb{R}^{d_z}$ of numerical features, and labels $y_1,\dots,y_T$ for $T$ tasks. Field $f$ has an embedding table with one row of width $d_e$ per vocabulary entry, and $e_f\in\mathbb{R}^{d_e}$ denotes the row looked up for the sample. The input of the network is
\begin{equation}
c^{(0)}=(e_1;\dots;e_F;z)\in\mathbb{R}^{d},\qquad d=Fd_e+d_z .
\label{eq:input}
\end{equation}
Task $t$ has a tower $f_t$ that outputs $\hat y_t=\sigma\big(f_t(h_t^{(L)})\big)$ from $h_t^{(L)}$, the task representation $h_t$ of Eq.~\eqref{eq:ple_gate} at the last of the $L$ levels, and $L_t$ is the binary cross-entropy between $y_t$ and $\hat y_t$ on one sample. For the real-valued gross merchandise value (GMV) target of the industrial dataset, the tower output is used without $\sigma$, and $L_t$ is a regression loss. All models minimize the empirical mean of $\sum_t w_t L_t$ with fixed task weights $w_t>0$ ($w_t=1$ on the public datasets). Gradients are taken per sample unless stated otherwise. We write $\Delta^{n}=\{p\in\mathbb{R}^{n}:p_i\ge0,\ \sum_ip_i=1\}$ for the probability simplex.

\subsection{Progressive Layered Extraction}
PLE stacks $L$ extraction levels, which we also call blocks. Level $\ell\in\{1,\dots,L\}$ contains $S$ shared experts and $E$ task experts for each task $t\in\{1,\dots,T\}$. Every expert is a multilayer perceptron (MLP) that maps its input to $\mathbb{R}^{d_h}$. For an input $c\in\mathbb{R}^{d}$, we write $e_{s,k}=\phi_{s,k}(c)$ for shared expert $k$ and $e_{t,j}=\phi_{t,j}(c)$ for expert $j$ of task $t$. The gate of task $t$, with parameters $W_{g,t}\in\mathbb{R}^{(S+E)\times d}$ and $b_{g,t}\in\mathbb{R}^{S+E}$, mixes the shared experts with the experts of task $t$:
\begin{align}
g_t&=\operatorname{softmax}(W_{g,t}\,c+b_{g,t})\in\Delta^{S+E},\nonumber\\
h_t&=\sum_{k=1}^{S}g_{t,k}\,e_{s,k}+\sum_{j=1}^{E}g_{t,S+j}\,e_{t,j}.
\label{eq:ple_gate}
\end{align}
A shared gate $g_s=\operatorname{softmax}(W_{g,s}\,c+b_{g,s})\in\Delta^{S+TE}$ mixes all $S+TE$ experts of the level in the same way and produces the shared output $h_s\in\mathbb{R}^{d_h}$. At the first level, every expert and gate reads $c^{(0)}$. At level $\ell{+}1$, the experts and the gate of task $t$ read the output $h_t^{(\ell)}$ of task $t$ at level $\ell$, and the shared experts and the shared gate read the shared output $h_s^{(\ell)}$ \citep{tang2020progressive}. Each tower reads the output $h_t^{(L)}$ of the last level. Throughout, $c$ denotes the input of the branch under consideration and $d$ its width. With a single level ($L=1$), PLE reduces to Customized Gate Control (CGC) \citep{tang2020progressive}, on which STOP builds.

\subsection{Gradient Interference Between Tasks}
Let $c$ be a representation produced by parameters $\theta$, such as the embedding rows or the weights of upstream experts, with Jacobian $J=\partial c/\partial\theta$, and let $\delta_t=\partial L_t/\partial c$ be the gradient that task $t$ sends into $c$. Then $\nabla_\theta L_t=J^\top\delta_t$, and tasks $i$ and $j$ conflict on $\theta$ when
\begin{equation}
\left\langle\nabla_\theta L_i,\nabla_\theta L_j\right\rangle=\delta_i^\top M\,\delta_j<0,\qquad M=JJ^\top .
\label{eq:conflict}
\end{equation}
A parameter is a conflict site whenever two or more tasks send non-zero gradient through it. In a PLE stack, the conflict sites are the embedding tables, every shared expert, the shared gates of all levels but the last, and any upstream expert read by a shared expert or a shared gate. At the last level, which has no shared gate, the gradient into shared expert $k$ is scaled by the gate weight, $\partial L_t/\partial e_{s,k}=g_{t,k}\,\partial L_t/\partial h_t$. Since $g_{t,k}>0$ under softmax, the conflict on that expert is multiplied by $g_{i,k}g_{j,k}>0$ and is attenuated but never removed. With at most two levels, as in our experiments, only the task gates of every level, the task experts of the last level, and the towers receive gradient from a single task.

\section{STOP}
\label{sec:method}

\begin{figure*}[t]
\centering
\includegraphics[width=\textwidth]{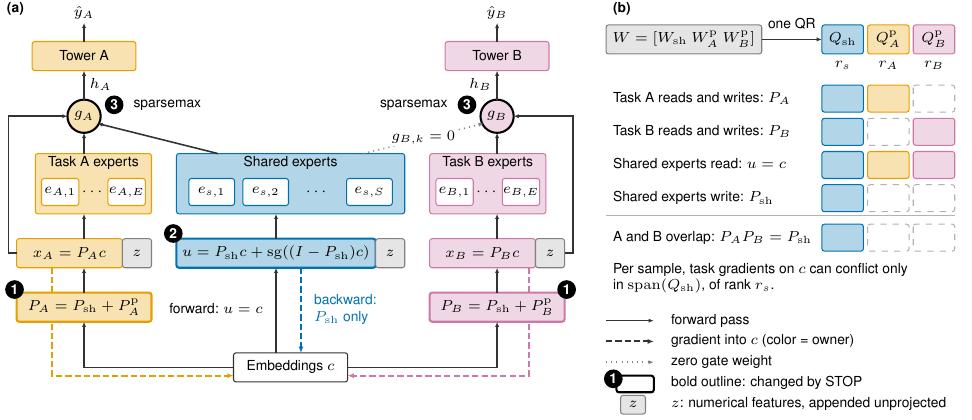}
\caption{Overview of STOP with a single block, shown for two tasks A and B. STOP changes only the components with a bold outline (\protect\ding{182}--\protect\ding{184}), and the experts and towers are as in CGC. \emph{(a)}~Solid arrows show the forward pass, and dashed arrows show the gradients into the embeddings~$c$. \protect\ding{182}~The gate and the experts of task~$t$ read the task view $x_t=P_tc$, with $P_t=P_{\mathrm{sh}}+P_t^{\mathrm{p}}$. \protect\ding{183}~The shared experts read $u=P_{\mathrm{sh}}c+\sg\big((I-P_{\mathrm{sh}})c\big)$, which equals $c$ in the forward pass but passes their gradient to $c$ only through $P_{\mathrm{sh}}$ (Eq.~\eqref{eq:st}). \protect\ding{184}~The sparsemax gates can assign exactly zero weight. On the sample shown, task~B assigns zero weight to every shared expert (dotted) and sends them no gradient. The numerical features~$z$ (gray) are appended unprojected. \emph{(b)}~One QR decomposition of the raw matrix~$W$ yields the orthonormal blocks $Q_{\mathrm{sh}}$, $Q_A^{\mathrm{p}}$, and $Q_B^{\mathrm{p}}$ of ranks $r_s$, $r_A$, and $r_B$ (Section~\ref{subsec:subspaces}). Columns are basis directions, not embedding coordinates. The shared experts read all directions but write only to $\spanop(Q_{\mathrm{sh}})$, and the views of two tasks overlap only there ($P_AP_B=P_{\mathrm{sh}}$, Eq.~\eqref{eq:pipj}). The gradients that training applies to the embedding tables can therefore conflict only within this rank-$r_s$ subspace, per sample and before optimizer preconditioning (Corollary~\ref{cor:total}).}
\label{fig:overview}
\end{figure*}

STOP changes only the inputs and gates of a PLE block (Figure~\ref{fig:overview}). Experts, towers, and losses are unchanged. Table~\ref{tab:overview} contrasts the two blocks.

\begin{table}[t]
\centering
\caption{Inputs and gating of a PLE block and a STOP block for task $t$.}
\label{tab:overview}
\begin{tabular}{lll}
\toprule
Component & PLE & STOP \\
\midrule
Task experts & $c$ & $x_t=(P_{\mathrm{sh}}+P_t^{\mathrm{p}})c$ \\
Shared experts & $c$ & $u=P_{\mathrm{sh}}c+\sg\big((I-P_{\mathrm{sh}})c\big)$ \\
Task gate input & $c$ & $x_t=(P_{\mathrm{sh}}+P_t^{\mathrm{p}})c$ \\
Gate function & softmax & sparsemax \\
\bottomrule
\end{tabular}
\end{table}

\subsection{Orthogonal Task Subspaces}
\label{subsec:subspaces}

For a block input $c\in\mathbb{R}^d$, we learn a single raw matrix $[\,W_{\mathrm{sh}}\;W_1^{\mathrm{p}}\;\cdots\;W_T^{\mathrm{p}}\,]\in\mathbb{R}^{d\times(r_s+\sum_t r_t)}$ and orthonormalize it \emph{jointly in one pass} with a differentiable QR decomposition. Slicing the orthonormalized columns yields $Q_{\mathrm{sh}}\in\mathbb{R}^{d\times r_s}$ and $Q_t^{\mathrm{p}}\in\mathbb{R}^{d\times r_t}$ such that
\begin{gather}
Q_{\mathrm{sh}}^\top Q_{\mathrm{sh}}=I,\quad Q_t^{\mathrm{p}\top}Q_t^{\mathrm{p}}=I,\nonumber\\
Q_t^{\mathrm{p}\top}Q_{\mathrm{sh}}=0,\quad Q_i^{\mathrm{p}\top}Q_j^{\mathrm{p}}=0\;\;(i\neq j),
\label{eq:structured_basis}
\end{gather}
which is feasible whenever $r_s+\sum_t r_t\le d$. The private ranks $r_t$ may differ between tasks. Task $t$ reads $r_s+r_t$ directions, $r_t$ of which are its own. A larger $r_t$ widens the view of the task gate and task experts (equivalent to a rank constraint on their first-layer weights, Proposition~\ref{prop:rank-equiv}) and enlarges the subspace in which only task $t$ writes to the embeddings (Corollary~\ref{cor:total}). In this per-sample sense, the private directions of task $t$ act like a task-specific embedding of width $r_t$ inside the shared table. They are not separate parameters, however: for a learned basis, every private subspace generally spans coordinates of every field. Every task therefore writes to every embedding row, and the private cross-task terms cancel only in the sum over the fields of a sample (Section~\ref{sec:limitations}). The ratio $r_t/r_s$ sets the share of private directions in the view of task $t$. A large ratio insulates the per-sample embedding gradients of task $t$ from those of the other tasks, reducing interference but also transfer, and a small ratio exposes these gradients to both. This insulation concerns what a task writes, not what it reads: the shared experts read the coordinates of every task (Section~\ref{subsec:leak}).

The QR decomposition orthonormalizes the column blocks in order, so each private subspace is orthogonal to the shared subspace and to the private subspaces of earlier tasks. When $r_s+\sum_t r_t$ equals the number of projected coordinates, as in our experiments, the subspaces form an orthogonal decomposition of the space spanned by these coordinates. The subspace of the last task is then the orthogonal complement of the others, whatever its raw columns, so these columns receive no gradient. More generally, the loss of task $t$ depends only on the raw columns of the shared block and of tasks $1,\dots,t$, so it can rotate the private subspaces of the tasks before $t$. It sends no gradient into the raw columns of later tasks, although their private subspaces can still move when the columns before them change. The learned subspaces can therefore depend on the task order, which we treat as a design choice: we use the task order of Section~\ref{sec:experiments} and do not vary it. A symmetric orthogonalization of the raw matrix, $W(W^\top W)^{-1/2}$ \citep{lowdin1950non}, would remove this dependence on the order.

With the projectors $P_{\mathrm{sh}}=Q_{\mathrm{sh}}Q_{\mathrm{sh}}^\top$ and $P_t^{\mathrm{p}}=Q_t^{\mathrm{p}}Q_t^{\mathrm{p}\top}$, task $t$ reads
\begin{equation}
x_t=P_t\,c,\qquad P_t=P_{\mathrm{sh}}+P_t^{\mathrm{p}} .
\label{eq:projection}
\end{equation}
The task gate and all $E$ task experts read $x_t$, and $P_{\mathrm{sh}}c$ is computed once and reused by every task and by the shared experts. When the input of the first block contains raw numerical features, its basis covers only the $Fd_e$ embedding coordinates, and we append the numerical features unprojected to every $x_t$. These features carry no parameters, so their gradients require no separation (Section~\ref{subsec:embed}).

The conditions in Eq.~\eqref{eq:structured_basis} determine how the task projectors interact. Each factor of the form $Q^\top Q'$ is either an identity or zero, so $P_{\mathrm{sh}}P_{\mathrm{sh}}=Q_{\mathrm{sh}}(Q_{\mathrm{sh}}^\top Q_{\mathrm{sh}})Q_{\mathrm{sh}}^\top=P_{\mathrm{sh}}$, $P_{\mathrm{sh}}P_j^{\mathrm{p}}=Q_{\mathrm{sh}}(Q_{\mathrm{sh}}^\top Q_j^{\mathrm{p}})Q_j^{\mathrm{p}\top}=0$, $P_i^{\mathrm{p}}P_{\mathrm{sh}}=0$, and $P_i^{\mathrm{p}}P_j^{\mathrm{p}}=0$ for $i\neq j$. Expanding the product therefore gives
\begin{equation}
P_iP_j=(P_{\mathrm{sh}}+P_i^{\mathrm{p}})(P_{\mathrm{sh}}+P_j^{\mathrm{p}})=P_{\mathrm{sh}}\qquad(i\neq j).
\label{eq:pipj}
\end{equation}
Geometrically, $P_i$ projects onto $\spanop(Q_{\mathrm{sh}})\oplus\spanop(Q_i^{\mathrm{p}})$. Since every projector is symmetric, any two vectors $a$ and $b$ satisfy $\langle P_ia,P_jb\rangle=a^\top P_{\mathrm{sh}}\,b$ for $i\neq j$. The shared subspace $\spanop(Q_{\mathrm{sh}})$ is therefore the intersection of the subspaces of two tasks, the largest subspace that they have in common, and its rank $r_s$ sets how much they share.

The shared experts read
\begin{equation}
u=P_{\mathrm{sh}}c+\sg\big((I-P_{\mathrm{sh}})c\big),
\label{eq:st}
\end{equation}
where $\sg$ denotes the stop-gradient, the identity in the forward pass with zero Jacobian. In the forward pass, $u=c$, so the shared experts read the full input, as in PLE. In the backward pass, $\partial u/\partial c=P_{\mathrm{sh}}$, so the gradient that they send into $c$ lies in $\spanop(Q_{\mathrm{sh}})$, the subspace that all tasks already share. Numerical features that bypass the projection are passed to the shared experts unchanged. Shared experts that read $P_{\mathrm{sh}}c$ alone would also send gradient only into $\spanop(Q_{\mathrm{sh}})$, but they would discard the private coordinates of $c$, and they lose accuracy in our experiments (Table~\ref{tab:ablation}). Shared experts that read $c$ would send gradient into the private subspaces of all tasks (Section~\ref{subsec:leak}). Eq.~\eqref{eq:st} is the subspace analogue of routing a shared embedding table only to the shared experts, as in STEM \citep{su2024stem}, but keeps their read access to the full input.

\subsection{Sparse Gating}
\label{subsec:gating}

We replace the softmax in Eq.~\eqref{eq:ple_gate} by
\begin{align}
g_t&=\operatorname{sparsemax}(W_{g,t}\,x_t+b_{g,t}),\nonumber\\
\operatorname{sparsemax}(a)&=\arg\min_{p\in\Delta^{S+E}}\lVert p-a\rVert_2 ,
\label{eq:sparsemax}
\end{align}
which has the closed form $p_i=\max(a_i-\tau,0)$, with $\tau$ chosen such that $\sum_i p_i=1$ \citep{martins2016sparsemax}. Since the largest weight is at most $1$, any logit at least $1$ below the largest logit receives weight exactly $0$. For shared expert $k$ with parameters $\theta_{s,k}$ and Jacobian $J_{s,k}=\partial e_{s,k}/\partial\theta_{s,k}$, Eq.~\eqref{eq:ple_gate} gives, per sample,
\begin{equation}
\langle\nabla_{\theta_{s,k}}L_i,\nabla_{\theta_{s,k}}L_j\rangle=g_{i,k}\,g_{j,k}\,\big\langle J_{s,k}^\top\tfrac{\partial L_i}{\partial h_i},\,J_{s,k}^\top\tfrac{\partial L_j}{\partial h_j}\big\rangle .
\label{eq:shared_conflict}
\end{equation}
Under softmax, $g_{i,k}g_{j,k}>0$, so this conflict is attenuated but never removed. Under sparsemax, it vanishes as soon as either task assigns zero weight to expert $k$, and a task that assigns zero weight to all $S$ shared experts sends them no gradient. Neither the projection nor the stop-gradient of Eq.~\eqref{eq:st} acts on the parameters of the shared experts, because the shared experts still read the full input. The two components are therefore complementary: orthogonal task subspaces control conflict on the embeddings, and sparse gating controls it on the shared experts. The task gate reads the task view $x_t$, so its gradient into $c$ belongs to the private route of task $t$ (Section~\ref{subsec:whyortho}).

The exact opt-out comes with exact zero gradients. On a sample on which a task assigns zero weight to a shared expert, it sends that expert no gradient, and a task whose gate excludes the shared experts on all samples cannot recover them through these weights. We therefore report, for each task, the fraction of samples with zero shared weight (Table~\ref{tab:zero}). Tasks may retain substantial shared weight, and we expect correlated tasks to do so.

The choice of gate does not affect the embedding guarantee, which Eq.~\eqref{eq:st} makes independent of routing (Section~\ref{subsec:leak}). Sparse gating removes the conflict between two tasks on a shared expert on the samples on which either task assigns that expert zero weight (Eq.~\eqref{eq:shared_conflict}). In our experiments, it raises the mean AUC on KuaiRand-1K, where the dense tasks leave the shared experts to the sparse tasks, and has no measurable effect on QK-Video, where the dense task relies on the shared experts (Section~\ref{subsec:routing}). We therefore treat the gate as a design choice, use sparse gating by default, and also report STOP with softmax gates (STOP-Soft). In practice, the gate can be selected on validation data, as the shared rank $r_s$ is.

\subsection{Computational Cost}
Orthogonal task subspaces add one $Fd_e\times(r_s+\sum_t r_t)$ matrix and one QR decomposition to the input block, computed in single precision. The shared-expert input of Eq.~\eqref{eq:st} reuses $P_{\mathrm{sh}}c$, and sparse gating changes only the normalization of the task gates. Neither adds parameters. At serving time, the basis is fixed, so each projector can be folded into the first-layer weights of the task gate and task experts that read it, since $W(P_tc)=(WP_t)c$ (Proposition~\ref{prop:rank-equiv}). The shared experts read $u=c$ in the forward pass. Inference therefore uses the parameters and computation of CGC, apart from the sparsemax normalization over $S{+}E$ logits, and needs neither the basis nor the QR decomposition.

\section{Theoretical Analysis}
\label{sec:analysis}

STOP restricts what each task branch reads, which raises two questions that the experiments alone cannot answer: whether the projection helps simply by adding capacity, and why the task subspaces must be \emph{mutually} orthogonal rather than merely low-rank. We answer both with two propositions and a corollary, elementary design results that state what the architecture guarantees rather than how it optimizes or generalizes (proofs in Appendix~\ref{app:proofs}). (C1) The projection adds no capacity, so any gain must come from optimization or estimation (Section~\ref{subsec:expressive}). (C2) Orthogonality of the task views outside the shared subspace is necessary and sufficient, for all gradients that the tasks send back, for the private-route gradients of different tasks to interact only within it. At the input block with $M=I$, this condition confines the per-sample conflict on the embeddings to the rank-$r_s$ shared subspace, including the gradient through the shared experts once they read the input of Eq.~\eqref{eq:st} (Section~\ref{subsec:whyortho}). (C3) This guarantee does not extend to deeper blocks, which motivates a single block (Section~\ref{subsec:limits}).

\subsection{Expressiveness of the Projected Branch}
\label{subsec:expressive}
Projecting the input of a task branch is equivalent to constraining the first-layer weights of an unprojected branch, so the projection cannot add capacity.
\begin{proposition}[Rank equivalence]
\label{prop:rank-equiv}
Let the task branch consist of a gate $\rho(W_gx+b_g)$, for any gating function $\rho$ such as softmax or sparsemax, and experts $\psi_j(W_jx+b_j)$ with arbitrary $\psi_j$, and let $Q$ have orthonormal columns with $P=QQ^\top$. The set of functions of $c$ realized by the branch applied to $Pc$ equals the set realized by the same branch applied to $c$ under the constraint $\rowspace(W)\subseteq\spanop(Q)$ for all $W\in\{W_g,W_1,\dots,W_E\}$. When $Q$ is learned, the realized class is the union of these constrained classes over all $Q$.
\end{proposition}
The projection is thus a constraint on the hypothesis class of PLE, a strict one whenever $r_s+r_t<d$. It acts as a regularizer and couples the $E{+}1$ input maps to a single subspace, so any gain must stem from estimation or optimization. Sparse gating, in contrast, changes the gating function itself.

\subsection{Orthogonality as the Non-Interference Condition}
\label{subsec:whyortho}
\label{subsec:embed}
Because the projection adds no capacity and orthonormalizing a single basis leaves the function class of each task branch unchanged, the case for orthogonal task subspaces cannot rest on the capacity of a branch and must rest on optimization or estimation (C1). Mutual orthogonality also restricts the joint class, since two tasks cannot read the same private directions. We analyze the optimization side. Let task $t$ read $x_t=A_tc$ for an arbitrary matrix $A_t\in\mathbb{R}^{m_t\times d}$, such as a projector, a bottleneck, or the identity, and let $\tilde\delta_t$ denote the gradient on $x_t$. The gradient that backpropagation sends from task $t$ into $c$ is $\gamma_t=\pi_t+s_t$, where $\pi_t=A_t^\top\tilde\delta_t$ passes through the task gate and task experts (the private route) and $s_t$ through the shared experts. Proposition~\ref{prop:ortho} concerns the private route, and Section~\ref{subsec:leak} treats $s_t$.

Let $c=c^{(0)}$ be the input of the first block (Eq.~\eqref{eq:input}), so that the parameters upstream of $c$ are the looked-up embedding rows, $\theta_f=e_f$. Then $J=\partial c/\partial\theta=[\,I;0\,]$ and $M=JJ^\top=\operatorname{diag}(I,0)$. Every embedding coordinate is its own parameter, and numerical coordinates carry no parameters. This assumes that each field looks up one row of a table of its own. Pooled multi-hot fields weight their rows, and embedding tables shared by several fields, for instance through hashing, place one parameter at several coordinates, so that $M\neq I$ and part (ii) below does not hold exactly. If every input coordinate is parameterized, for instance because all features are embedded or bucketized, then $M=I$, the gradient on $c$ coincides with the gradient on the looked-up embedding rows, and the representation-level statement becomes a statement about parameters.

\begin{proposition}[Non-interference condition]
\label{prop:ortho}
(i) For any task views $A_i,A_j$,
\begin{equation}
\langle A_i^\top\tilde\delta_i,\,A_j^\top\tilde\delta_j\rangle=\tilde\delta_i^\top A_iA_j^\top\tilde\delta_j ,
\end{equation}
which vanishes for all $\tilde\delta_i,\tilde\delta_j$ if and only if $A_iA_j^\top=0$, that is, if the row spaces are orthogonal. More generally, for a subspace $\mathcal{S}$ with orthogonal projector $P_{\mathcal{S}}$, the components of the two gradients outside $\mathcal{S}$ satisfy $\langle(I-P_{\mathcal{S}})A_i^\top\tilde\delta_i,(I-P_{\mathcal{S}})A_j^\top\tilde\delta_j\rangle=\tilde\delta_i^\top A_i(I-P_{\mathcal{S}})A_j^\top\tilde\delta_j$, which vanishes for all $\tilde\delta_i,\tilde\delta_j$ if and only if $A_i(I-P_{\mathcal{S}})A_j^\top=0$. With $A_t=Q_t^\top$ and $Q_t=[Q_{\mathrm{sh}}\;Q_t^{\mathrm{p}}]$ from Eq.~\eqref{eq:structured_basis}, $Q_i^\top Q_j$ for $i\neq j$ is the $(r_s+r_i)\times(r_s+r_j)$ block matrix $\left(\begin{smallmatrix}I_{r_s}&0\\0&0\end{smallmatrix}\right)$, so the cross-task term involves only the $r_s$ shared coordinates. Moreover, if $A_t$ has orthonormal rows, as $A_t=Q_t^\top$, then $\lVert A_t^\top\tilde\delta_t\rVert=\lVert\tilde\delta_t\rVert$, and for the projector $A_t=P_t$, $\lVert P_t\tilde\delta_t\rVert\le\lVert\tilde\delta_t\rVert$, with equality if and only if $\tilde\delta_t\in\spanop(Q_t)$, so the view never amplifies the gradient of task $t$ and removes only its component outside the view. (ii) At the input block with $M=I$, the private-route gradients $\pi_t=P_t\tilde\delta_t$ of one sample on the embedding parameters satisfy $\langle\pi_i,\pi_j\rangle=\tilde\delta_i^\top P_{\mathrm{sh}}\tilde\delta_j$ for $i\neq j$, and their components orthogonal to $\spanop(Q_{\mathrm{sh}})$ are orthogonal to each other.
\end{proposition}
Orthogonality outside the shared subspace, $A_i(I-P_{\mathrm{sh}})A_j^\top=0$, is therefore necessary and sufficient for removing private-route interference outside it for all gradients $\tilde\delta_i,\tilde\delta_j$. Full orthogonality, $A_iA_j^\top=0$, is the special case without a shared subspace. For the gradients that actually arise, which lie in the row spaces of the downstream first-layer weights, the condition is sufficient but not necessary. As a guarantee that must hold whatever the downstream weights are, it is both necessary and sufficient. STOP satisfies orthogonality outside the shared subspace, since $P_i(I-P_{\mathrm{sh}})P_j=P_{\mathrm{sh}}-P_{\mathrm{sh}}=0$ by Eq.~\eqref{eq:pipj}, but does not remove interference inside the shared subspace: its views share $\spanop(Q_{\mathrm{sh}})$, so $A_iA_j^\top\neq0$, and $r_s$ is the dimension of the subspace in which interference remains. Designs that do not enforce orthogonality, such as unconstrained bottlenecks or tied maps $W_tW_t^\top$, leave the overlap to training, and Table~\ref{tab:ablation} measures it for the tied maps. Orthogonality also has limits. It adds no capacity (Proposition~\ref{prop:rank-equiv}), acts at the representation level, and is exact only on the embeddings of the input block (part (ii)). On its own, it does not restrict the route through the shared experts, which requires the stop-gradient of Eq.~\eqref{eq:st}.

By part (ii), only the shared subspace can carry private-route conflict on the embeddings of a sample. Two qualifications apply. First, with raw numerical features, the parameter-space inner product is $\pi_i^\top M\pi_j$ with $M=\operatorname{diag}(I,0)$, and $P_i^{\mathrm{p}}MP_j^{\mathrm{p}}\neq0$ in general because $M$ does not commute with the projectors. Exact separation then requires the bases to lie in the embedding coordinates. STOP achieves this by projecting only the embedding part of $c$ and passing the numerical features through unprojected. Alternatively, bucketizing and embedding every numerical feature also yields $M=I$.

Second, the guarantee is exact per sample. When two samples look up the same row, their gradients on that row add up, and the cross-sample term involves only the coordinates of that field. This coordinate restriction does not commute with the projectors either, so mini-batch gradients are not separated exactly, but the separation largely survives in them (Sections~\ref{subsec:ablation} and~\ref{sec:limitations}).

\subsubsection{The Shared-Expert Route}
\label{subsec:leak}
Proposition~\ref{prop:ortho} covers only the private route. Let $\eta_t=\partial L_t/\partial u$ be the gradient that task $t$ sends into the shared-expert input. If the shared experts read $c$, then $s_t=\eta_t$ is unrestricted and can reach the private subspaces of other tasks, so part (ii) extends to the full gradients $\gamma_t$ only on samples on which both tasks assign zero weight to every shared expert (then $s_t=0$). With Eq.~\eqref{eq:st}, $s_t=P_{\mathrm{sh}}\eta_t\in\spanop(Q_{\mathrm{sh}})\subseteq\spanop(Q_t)$ on every sample, which extends part (ii) to the full backpropagated gradient.
\begin{corollary}[Backpropagated gradient]
\label{cor:total}
Let the shared experts read $u$ from Eq.~\eqref{eq:st}. At the input block with $M=I$, the per-sample gradients $\gamma_t=P_t\tilde\delta_t+P_{\mathrm{sh}}\eta_t$ that backpropagation sends to the embedding parameters satisfy $\langle\gamma_i,\gamma_j\rangle=\hat\delta_i^\top P_{\mathrm{sh}}\hat\delta_j$ with $\hat\delta_t=\tilde\delta_t+P_{\mathrm{sh}}\eta_t$, and their components orthogonal to $\spanop(Q_{\mathrm{sh}})$ are $P_t^{\mathrm{p}}\tilde\delta_t$ and orthogonal to each other, whatever the gate weights.
\end{corollary}
The embedding guarantee therefore no longer depends on routing, and it holds for the basis of every training step, whatever its value. Sparse gating keeps its role on the parameters of the shared experts (Eq.~\eqref{eq:shared_conflict}), on which the stop-gradient does not act: a task that opts out of them has $\eta_t=0$ and stops writing to the shared subspace through them. Corollary~\ref{cor:total} constrains what each task writes, not what it reads. Because of the stop-gradient, $\gamma_t$ is the gradient that training applies, not the exact gradient of $L_t$ with respect to $c$, which also contains $(I-P_{\mathrm{sh}})\eta_t$, and the shared experts still read all of $c$ in the forward pass. This read access is intended, since it is the route through which positive transfer reaches the shared experts, and the gate of STEM makes the same trade-off with its own stop-gradient \citep{su2024stem}. What the stop-gradient rules out is that a task writes, through the shared experts, to the private subspace of another task.

\subsubsection{Deeper Blocks}
\label{subsec:limits}
The guarantee of part (ii) does not extend to deeper blocks (C3). Part (ii) relies on $M=I$, which holds only at the input block, where every coordinate of $c$ is its own parameter. In deeper blocks, $c$ is an expert output whose coordinates all depend on shared weights, so $M=JJ^\top$ is in general not a multiple of the identity, and gradients that are orthogonal on $c$ can still conflict on the parameters (Eq.~\eqref{eq:conflict}). The multi-level design of PLE (Section~\ref{sec:background}) illustrates a second obstacle. Its shared gate mixes the experts of every task into $h_s$, which the shared experts of the next level read, and every task gate there mixes these shared experts. The gradient of task $j$ thus reaches the experts of task $i$ and, through them, the private subspace of task $i$. Stacking STOP blocks in this way would reopen the cross-task routes that Corollary~\ref{cor:total} closes at the input block. We therefore use a single block and leave multi-block designs to future work (Section~\ref{sec:conclusion}).

\section{Experiments}
\label{sec:experiments}

The experiments compare STOP with uncontrolled sharing (CGC and PLE) and with duplicated embedding tables (STEM), and test which of its controls account for the gain.

\subsection{Experimental Setup}

\paragraph{Datasets.} We evaluate on two public benchmarks (Table~\ref{tab:datasets}) and one industrial dataset. From \emph{QK-Video}, the video subset of Tenrec \citep{yuan2022tenrec}, we use the click-through rate (CTR) subset of about 1M users and 120M impressions, with two tasks (click and like) and only categorical fields. Keeping every clicked impression and sampling two non-clicked impressions per click gives 86.64M samples, which we split randomly into training, validation, and test sets in the ratio 8:1:1. \emph{KuaiRand-1K} \citep{gao2022kuairand} contains user, video, and log features of a short-video platform. We predict seven tasks (click, like, hate, comment, forward, long view, and profile enter, written Profile in the tables) and split chronologically in the ratio 8:1:1. \emph{Industrial} contains interaction logs of Walmart's e-commerce platform, with four tasks (click, conversion, app visit, and GMV). We collected 59.85M samples and split them in the ratio 8:1:1. Because the data are proprietary, we give no further statistics.

\begin{table}[t]
\centering
\caption{Statistics of the public datasets. $d_e$ is the embedding dimension of the categorical fields. The tasks of each dataset are listed in the text.}
\label{tab:datasets}
\begin{tabular}{lrcccc}
\toprule
Dataset & Samples & Categorical fields & Numerical features & $d_e$ & Tasks \\
\midrule
QK-Video    & 86.64M & 15 & 0   & 32 & 2 \\
KuaiRand-1K & 5.06M  & 35 & 10  & 16 & 7 \\
\bottomrule
\end{tabular}
\end{table}

\begin{table*}[t]
\centering
\small
\caption{Test AUC (top) and AP (bottom), in \%, on KuaiRand-1K, averaged over three seeds. Avg.\ is the mean over tasks, with $\pm$ the standard deviation over seeds (per task in Table~\ref{tab:kuai-std}), and Gain is the difference in Avg.\ from the single-task models. \#Params is the number of parameters in \% of CGC (the single-task total is that of all seven models). The best result in each column is in bold, except for Gain, where no positive value exceeds the standard deviations over seeds of both models. STOP-Sparse is STOP with sparse gating, and STOP-Soft replaces sparse gating by softmax gating (Section~\ref{subsec:gating}).}
\label{tab:main-kuai}
\begin{tabular*}{\textwidth}{@{\extracolsep{\fill}}l*{7}{w{c}{1cm}}ccc@{}}
\toprule
Model & Click & Like & Hate & Comment & Forward & Long view & Profile & Avg. & Gain & \#Params \\
\midrule
\multicolumn{11}{@{}l}{\emph{AUC (\%)}} \\
Single-Task               & 77.91 & 92.15 & 85.15 & \textbf{90.35} & \textbf{86.30} & 79.08 & \textbf{84.79} & 85.10{\scriptsize$\pm$0.08} & -- & 565.6 \\
Shared-Bottom             & \textbf{78.01} & 91.98 & 83.61 & 89.65 & 84.91 & 79.18 & 84.55 & 84.55{\scriptsize$\pm$0.24} & $-$0.55 & 82.6 \\
MMoE                      & \textbf{78.01} & 91.96 & 83.13 & 89.60 & 84.84 & 79.16 & 84.48 & 84.45{\scriptsize$\pm$0.53} & $-$0.65 & 83.7 \\
Sluice                    & 77.90 & 91.94 & 83.73 & 89.87 & 85.61 & 79.17 & 84.50 & 84.67{\scriptsize$\pm$0.57} & $-$0.43 & 89.5 \\
CGC                       & 77.98 & 91.90 & 82.57 & 89.31 & 84.35 & 79.17 & 84.42 & 84.24{\scriptsize$\pm$0.34} & $-$0.86 & 100.0 \\
PLE                       & 77.92 & 92.09 & 84.45 & 89.65 & 85.64 & 79.13 & 84.66 & 84.79{\scriptsize$\pm$0.48} & $-$0.31 & 117.9 \\
STEM                      & 77.94 & 91.89 & \textbf{85.33} & 89.74 & 85.54 & 79.17 & 84.59 & 84.89{\scriptsize$\pm$0.22} & $-$0.21 & 664.9 \\
\midrule
\textbf{STOP-Sparse}             & 77.94 & \textbf{92.20} & 85.31 & 90.13 & 86.21 & 79.36 & 84.76 & \textbf{85.13}{\scriptsize$\pm$0.24} & +0.03 & 100.4 \\
\textbf{STOP-Soft}        & 77.92 & 92.13 & 83.53 & 89.61 & 85.80 & \textbf{79.42} & 84.77 & 84.74{\scriptsize$\pm$0.37} & $-$0.36 & 100.4 \\
\midrule
\multicolumn{11}{@{}l}{\emph{AP (\%)}} \\
Single-Task               & 66.27 & 38.03 & 0.30 & \textbf{8.85} & 1.95 & 55.40 & 10.79 & 25.94{\scriptsize$\pm$0.13} & -- &  \\
Shared-Bottom             & \textbf{66.82} & 37.48 & 0.32 & 7.50 & 1.78 & 55.77 & 10.73 & 25.77{\scriptsize$\pm$0.09} & $-$0.17 &  \\
MMoE                      & 66.72 & 36.96 & 0.24 & 7.29 & 1.59 & 55.68 & 10.58 & 25.58{\scriptsize$\pm$0.17} & $-$0.36 &  \\
Sluice                    & 66.60 & 37.57 & 0.30 & 8.15 & 1.87 & 55.73 & 10.67 & 25.84{\scriptsize$\pm$0.35} & $-$0.10 &  \\
CGC                       & 66.73 & 37.37 & 0.24 & 7.64 & 1.72 & 55.68 & 10.59 & 25.71{\scriptsize$\pm$0.23} & $-$0.23 &  \\
PLE                       & 66.67 & 37.52 & 0.32 & 8.30 & 2.00 & 55.72 & 10.79 & 25.90{\scriptsize$\pm$0.16} & $-$0.04 &  \\
STEM                      & 66.60 & 36.28 & 0.22 & 6.95 & 1.48 & 55.63 & 10.50 & 25.38{\scriptsize$\pm$0.24} & $-$0.56 &  \\
\midrule
\textbf{STOP-Sparse}             & 66.73 & 37.66 & 0.32 & 7.96 & \textbf{2.03} & 56.14 & 10.84 & 25.95{\scriptsize$\pm$0.05} & +0.01 &  \\
\textbf{STOP-Soft}        & 66.71 & \textbf{38.13} & \textbf{0.35} & 8.28 & 1.82 & \textbf{56.23} & \textbf{10.91} & \textbf{26.06}{\scriptsize$\pm$0.06} & +0.12 &  \\
\bottomrule
\end{tabular*}
\end{table*}

\begin{table}[t]
\centering
\caption{Test AUC (\%) and average precision (AP, \%) on QK-Video, averaged over three seeds, with $\pm$ the standard deviation over seeds in the Avg.\ columns (per task in Table~\ref{tab:qk-std}). \#Params is the number of parameters in \% of CGC (the single-task total is that of both models). The best result in each column is in bold. STOP-Sparse is STOP with sparse gating, and STOP-Soft replaces sparse gating by softmax gating (Section~\ref{subsec:gating}).}
\label{tab:main-qk}
\begin{tabular}{lccccccc}
\toprule
 & \multicolumn{2}{c}{Click} & \multicolumn{2}{c}{Like} & \multicolumn{2}{c}{Avg.} & \\
\cmidrule(lr){2-3}\cmidrule(lr){4-5}\cmidrule(lr){6-7}
Model & AUC & AP & AUC & AP & AUC & AP & \#Params \\
\midrule
Single-Task   & 79.29 & 65.34 & \textbf{92.27} & \textbf{37.29} & \textbf{85.78}{\scriptsize$\pm$0.07} & \textbf{51.32}{\scriptsize$\pm$0.11} & 194.0 \\
\midrule
Shared-Bottom & 79.35 & \textbf{65.48} & 91.96 & 36.92 & 85.66{\scriptsize$\pm$0.03} & 51.20{\scriptsize$\pm$0.03} & 97.5 \\
MMoE          & 79.33 & 65.42 & 91.97 & 36.88 & 85.65{\scriptsize$\pm$0.04} & 51.15{\scriptsize$\pm$0.08} & 98.0 \\
Sluice        & 79.35 & 65.45 & 92.01 & 36.90 & 85.68{\scriptsize$\pm$0.02} & 51.18{\scriptsize$\pm$0.01} & 98.0 \\
CGC           & 79.28 & 65.33 & 91.95 & 36.48 & 85.61{\scriptsize$\pm$0.02} & 50.91{\scriptsize$\pm$0.16} & 100.0 \\
PLE           & 79.26 & 65.29 & 91.82 & 36.29 & 85.54{\scriptsize$\pm$0.11} & 50.79{\scriptsize$\pm$0.30} & 103.0 \\
STEM          & 79.24 & 65.25 & 92.20 & 37.04 & 85.72{\scriptsize$\pm$0.04} & 51.15{\scriptsize$\pm$0.01} & 293.9 \\
\midrule
\textbf{STOP-Sparse} & 79.35 & 65.45 & 92.08 & 37.09 & 85.71{\scriptsize$\pm$0.07} & 51.27{\scriptsize$\pm$0.07} & 100.1 \\
\textbf{STOP-Soft} & \textbf{79.36} & 65.47 & 92.13 & 37.10 & 85.74{\scriptsize$\pm$0.06} & 51.28{\scriptsize$\pm$0.05} & 100.1 \\
\bottomrule
\end{tabular}
\end{table}

\begin{table}[t]
\centering
\caption{Mean relative change (\%) from the single-task models on the industrial dataset, averaged over three seeds: the improvement in test AUC and AP, for which higher is better, and, for GMV, the increase in MAE and RMSE, for which lower is better. Absolute values and standard deviations over seeds are withheld for confidentiality. Best per column in bold, over all rows including STOP-Soft. \#Params is the number of parameters in \% of CGC (the single-task total is that of all four models). STOP-Sparse and STOP-Soft are as in Table~\ref{tab:main-kuai}.}
\label{tab:main-ind}
\begin{tabular}{lccccccccc}
\toprule
 & \multicolumn{2}{c}{Click} & \multicolumn{2}{c}{Conversion} & \multicolumn{2}{c}{App visit} & \multicolumn{2}{c}{GMV} & \\
\cmidrule(lr){2-3}\cmidrule(lr){4-5}\cmidrule(lr){6-7}\cmidrule(lr){8-9}
Model & AUC & AP & AUC & AP & AUC & AP & MAE & RMSE & \#Params \\
\midrule
Single-Task       & -- & -- & -- & -- & -- & -- & -- & -- & 275.1 \\
\midrule
Shared-Bottom     & $-$0.21 & $-$0.89 & +0.02 & +0.01 & $-$0.03 & $-$0.12 & +5.82 & +8.39 & 72.2 \\
MMoE              & +0.11 & +0.07 & $-$0.07 & $-$0.12 & $-$0.08 & $-$0.11 & +6.91 & +5.38 & 75.3 \\
Sluice            & $-$0.01 & $-$0.03 & +0.02 & +0.03 & $-$0.12 & $-$0.07 & +2.00 & +4.26 & 81.4 \\
CGC               & +0.16 & +0.12 & $-$0.03 & $-$0.03 & +0.02 & \textbf{+0.16} & +2.22 & +3.15 & 100.0 \\
PLE               & $-$0.07 & $-$0.05 & \textbf{+0.04} & +0.02 & +0.04 & +0.13 & +1.95 & +2.15 & 121.1 \\
STEM              & +0.14 & +0.14 & +0.03 & +0.06 & $-$0.02 & $-$0.12 & +3.64 & +2.78 & 375.0 \\
\midrule
\textbf{STOP-Sparse}     & \textbf{+0.17} & \textbf{+0.16} & +0.03 & \textbf{+0.08} & +0.04 & +0.15 & \textbf{+1.35} & \textbf{+1.83} & 100.7 \\
\textbf{STOP-Soft}     & +0.13 & +0.12 & +0.02 & +0.07 & \textbf{+0.05} & +0.15 & +1.47 & +1.87 & 100.7 \\
\bottomrule
\end{tabular}
\end{table}

\paragraph{Feature handling.} Categorical fields are mapped to vocabulary indices fitted on the training split, and numerical features are standardized with training-split statistics. The standardized numerical features enter the network without embeddings and bypass the task projection (Section~\ref{subsec:subspaces}). This preprocessing is identical for all models.

\paragraph{Metrics.} We report per-task test AUC and average precision (AP), and for GMV, a regression target, the mean absolute error (MAE) and the root mean squared error (RMSE) instead. Avg.\ is the mean over tasks, and Gain is the difference in Avg.\ from the single-task models, so a positive Gain means that the multi-task model is ahead of the single-task models. We write AUC$_m$ and AP$_m$ for the mean test AUC and AP over tasks, which are the Avg.\ columns of the AUC and AP panels, and AUC$_m$ is the performance measure in Table~\ref{tab:ablation} and Figure~\ref{fig:rs}. In Table~\ref{tab:zero}, $\Delta$AUC is the gain in the test AUC of a task from sparse gating. \#Params counts all trainable parameters. On KuaiRand-1K, every table and figure reports the mean over three seeds, and $\pm$, where shown, gives the standard deviation (Appendix~\ref{app:impl}). Tables~\ref{tab:zero} and~\ref{tab:mechanism} report means only. On the industrial dataset, all metrics are mean relative changes from the single-task models, averaged over three seeds: improvements in AUC and AP, where higher is better, and increases in MAE and RMSE, where lower is better. In CTR prediction, an improvement of 0.001 in the AUC of a task (0.1 points in our tables) is regarded as practically significant, because small gains in accuracy translate into measurable revenue at scale \citep{song2019autoint}. We use this threshold only as a reference for per-task differences. It is not a test of statistical significance and does not transfer to means over tasks or to relative improvements.

In the analyses of Tables~\ref{tab:ablation}, \ref{tab:zero}, and~\ref{tab:mechanism} and Figure~\ref{fig:rs}, AUC$_m$ and $\Delta$AUC are computed on the full test set, and the gradient cosines and routing statistics on random test samples at the selected checkpoint (Appendix~\ref{app:impl}). On KuaiRand-1K, every model in Tables~\ref{tab:ablation}, \ref{tab:zero}, and~\ref{tab:mechanism} is analyzed on the same 100,352 test samples, drawn at random and split into 98 mini-batches of 1024. On QK-Video, whose split is random, the routing statistics use the first 50,000 test samples, the same for all models. The \emph{embedding cosine} is the per-sample cosine between the gradients of the losses of tasks $i$ and $j$ with respect to the embedding rows looked up by that sample, averaged over samples and task pairs. It is invariant to the task weights $w_t$, and its numerator is the inner product characterized by Proposition~\ref{prop:ortho}(ii) and Corollary~\ref{cor:total}. The \emph{overlap} is $\lVert Q_i^\top Q_j\rVert_F^2$ averaged over task pairs, computed for the tied maps on the orthonormalized $W_t$, and equals the shared rank $r_s$ for STOP by construction.

\paragraph{Baselines and controls.} The baselines are single-task MLPs, Shared-Bottom \citep{caruana1997multitask}, MMoE \citep{ma2018modeling}, Sluice \citep{ruder2017sluice}, CGC and a two-level PLE, both wired as in \citet{tang2020progressive} (Section~\ref{sec:background}), and STEM \citep{su2024stem}, which learns task-specific embedding tables. The control for orthogonal task subspaces (Table~\ref{tab:ablation}) replaces them by tied low-rank maps $W_tW_t^\top$. All multi-task models use the same expert architecture.

\subsection{Overall Performance}
Tables~\ref{tab:main-kuai}, \ref{tab:main-qk}, and~\ref{tab:main-ind} compare STOP with all baselines on KuaiRand-1K, QK-Video, and the industrial dataset. The main comparisons are with CGC, which differs from STOP only in the inputs of the task branches and of the shared experts and in the gate function (Table~\ref{tab:overview}), with PLE, which stacks two CGC levels, and with STEM, which separates tasks at the embedding level through additional tables. STOP-Sparse is STOP as defined in Section~\ref{sec:method}, with sparse gating, and STOP-Soft is STOP with softmax gates. Unless stated otherwise, STOP refers to STOP-Sparse, comparisons among the multi-task models refer to STOP-Sparse and the baselines, and STOP-Soft is discussed after the baselines for each dataset.

\paragraph{KuaiRand-1K.} Among STOP and the multi-task baselines, STOP attains the highest AUC$_m$ ($85.13\pm0.24$) and AP$_m$ ($25.95\pm0.05$) (Table~\ref{tab:main-kuai}). It improves on CGC by 0.89 AUC$_m$ points with 0.4\% more parameters (70.88M against 70.57M). A second level helps less than STOP at a higher cost: PLE has 18\% more parameters than CGC (83.20M against 70.57M) and improves AUC$_m$ by 0.55 points (84.79) and AP$_m$ by 0.19 (25.90), against 0.89 and 0.24 for STOP. Apart from STEM, which we discuss below, the strongest baselines are PLE and Sluice, which STOP exceeds by 0.34 and 0.46 points. STOP is also 0.36 points above the ablation CGC\,+\,sparsemax (Table~\ref{tab:ablation}). Per task, it is ahead of every multi-task baseline on five of the seven tasks in AUC, all but click and hate, on which it is within 0.07 and 0.02 points of the best one. In AP, it is ahead of or tied with every multi-task baseline on five tasks (like, hate, forward, long view, and profile enter).

STOP is also 0.24 points above STEM (84.89) in AUC$_m$ and 0.57 points above it in AP$_m$, with about 15\% of the parameters of STEM (469.19M). STEM keeps $T{+}1$ embedding tables, whereas STOP shares a single table and adds only the $Fd_e\times(r_s+\sum_t r_t)$ joint basis ($560\times560$, or 0.31M parameters), at almost no parameter cost over CGC. In exchange, STOP separates the tasks exactly per sample, in the sum over fields, rather than on each embedding row as the disjoint tables of STEM do (Section~\ref{subsec:subspaces}), and the separation largely survives in mini-batches (Section~\ref{subsec:ablation}). The AUC$_m$ margin over STEM is about one standard deviation over seeds. Moreover, STEM is evaluated only at full table width and with softmax gates, and STOP-Soft, without sparse gating, is below it in AUC$_m$ (see below). STOP is the only multi-task model that is not below the single-task models in AUC$_m$ and AP$_m$, with less than a fifth of their parameters (seven independent models of 57.02M parameters each). Its AUC$_m$ is 0.03 points higher and its AP$_m$ 0.01 points higher, both well within the standard deviation over seeds. Each single-task model, however, has only the architecture of a task tower (Appendix~\ref{app:impl}), so this comparison mixes transfer with the capacity of the experts.

Every multi-task baseline falls below the single-task models in both metrics, and the loss is concentrated on the sparse tasks: CGC is 2.58 AUC points below them on hate, 1.95 on forward, and 1.04 on comment. STOP reduces the losses on forward and comment the most (to 0.09 and 0.22) and, like STEM, is above the single-task models on hate (by 0.16). It is also above them on click, like, and long view ($+0.28$ on long view) and within 0.03 points on profile enter. Hate and forward, the two rarest tasks (0.17\% and 0.08\% positives, about 860 and 400 positives in the test set), together carry 0.66 of the 0.89-point gain of STOP over CGC. They are also the least stable: across models, the standard deviation over seeds of the AUC of hate ranges from 1.17 to 2.30 points and that of forward reaches 1.93, against 0.24 for the AUC$_m$ of STOP (Table~\ref{tab:kuai-std}). Despite this variation, STOP is 2.74 points ahead of CGC on hate, and it stays ahead in AUC$_m$ when hate, or hate and forward, are excluded. Without hate, the AUC$_m$ of STOP equals that of the single-task models (85.10), whereas every multi-task baseline stays between 0.25 (PLE) and 0.58 (CGC) points below them. STEM, which is above STOP on hate, falls 0.28 points below them. Without hate and forward, STOP is 0.32 points above CGC, 0.19 above PLE, and 0.21 above STEM. The AP of the two rarest tasks stays below 3\% for every model and is too small to separate the models reliably. STOP-Soft reaches an AUC$_m$ of 84.74, still 0.50 points above CGC but below PLE and STEM, and the highest AP$_m$ of all models (26.06). On KuaiRand-1K, sparse gating is thus what lifts STOP above the other models in AUC$_m$, at a cost of 0.11 points in AP$_m$ (Section~\ref{subsec:routing}).

\paragraph{QK-Video.} Among STOP and the multi-task baselines, STOP attains the highest AP$_m$ ($51.27\pm0.07$) and the second-highest AUC$_m$ ($85.71\pm0.07$), 0.01 points below STEM (85.72), well within the standard deviation over seeds (Table~\ref{tab:main-qk}). It improves on CGC by 0.10 AUC$_m$ points and 0.36 AP$_m$ points with 0.1\% more parameters. The gain in AUC$_m$ is small but exceeds the standard deviation over seeds of both models (0.07 and 0.02). A second level does not help on this dataset: PLE has 3\% more parameters than CGC and is 0.07 AUC$_m$ points and 0.12 AP$_m$ points below it. STEM, with about three times the parameters of STOP, is 0.01 points higher in AUC$_m$ but 0.12 points lower in AP$_m$. The two models trade off across tasks: STEM is 0.12 AUC points above STOP on like, whereas STOP is 0.05 points above it in the AP of like and 0.11 AUC and 0.20 AP points above it on click. On click, STOP ties Shared-Bottom and Sluice, the best multi-task baselines in AUC, and is within 0.03 AP points of the best model, Shared-Bottom. No multi-task model reaches the single-task models, which attain the highest AUC$_m$ (85.78) and AP$_m$ (51.32) with about twice the parameters of CGC. The loss is concentrated on like, on which every multi-task model is between 0.07 (STEM) and 0.45 (PLE) AUC points below them (0.19 for STOP), whereas on click STOP and the multi-task baselines gain at most 0.06 points. STOP-Soft attains an AUC$_m$ of 85.74 and an AP$_m$ of 51.28. Its AUC$_m$ exceeds that of STOP by 0.03 points, which is smaller than the standard deviation over seeds, so sparse gating does not help on this dataset (Section~\ref{subsec:routing}).

\paragraph{Industrial dataset.} Because the absolute values are confidential, Table~\ref{tab:main-ind} reports only relative changes from the single-task models. Among STOP and the multi-task baselines, only STOP improves on the single-task models on all six classification metrics, and STOP is best or tied on six of the eight metrics. On the remaining two, PLE is slightly ahead on the AUC of conversion (0.04 against 0.03) and CGC on the AP of app visit (0.16 against 0.15). No multi-task model matches the single-task models on GMV: every one has a higher MAE and RMSE. STOP comes closest, 1.35\% above them in MAE and 1.83\% in RMSE, against 1.95\% and 2.15\% for PLE and 2.22\% and 3.15\% for CGC. STOP outperforms STEM on seven of the eight metrics and ties it on the AUC of conversion, with about a quarter of its parameters and 0.7\% more than CGC. STEM falls below CGC in AUC on click and app visit, and below the single-task models on app visit. STOP-Soft is behind STOP-Sparse on six of the eight metrics, by 0.01 to 0.12 points, ties it on the AP of app visit, and is ahead only on the AUC of app visit (+0.05 against +0.04). STOP-Sparse is thus slightly ahead on this dataset, most in the MAE of GMV (by 0.12). We report no standard deviations for this dataset, and the classification metrics of STOP, CGC, and STOP-Soft differ by at most 0.11 points of relative improvement. We therefore regard STOP as on par with CGC in classification and do not claim that sparse gating helps here. The advantage of STOP over STEM is largest on app visit and GMV.

\subsection{Ablation Study}
\label{subsec:ablation}
\begin{table}[t]
\centering
\small
\setlength{\tabcolsep}{4pt}
\caption{Ablation of STOP on KuaiRand-1K ($r_s=20$), mean over three seeds; $\pm$ gives the standard deviation. Basis: how the task subspaces are built; SE input: input of the shared experts; Gate: gating function of the task gates. Cos.\ and Out.\ are $\times100$, and Out.\ is given per sample and for mini-batches of 1024 samples.}
\label{tab:ablation}
\begin{tabular}{llllcccccc}
\toprule
 & & & & & & & \multicolumn{2}{c}{Out.} & \\
\cmidrule(lr){8-9}
Model & Basis & SE input & Gate & AUC$_m$ & AP$_m$ & Cos. & Sample & Batch & Overlap \\
\midrule
\multicolumn{10}{@{}l}{\emph{Components}} \\
CGC                      & -- & $c$ & softmax & 84.24{\scriptsize$\pm$0.34} & 25.71{\scriptsize$\pm$0.23} & 20.87 & -- & -- & -- \\
CGC + sparsemax          & -- & $c$ & sparsemax & 84.77{\scriptsize$\pm$0.30} & 25.85{\scriptsize$\pm$0.13} & 16.01 & -- & -- & -- \\
STOP-Soft                & joint & Eq.~\eqref{eq:st} & softmax & 84.74{\scriptsize$\pm$0.37} & 26.06{\scriptsize$\pm$0.06} & 26.22 & 0.00 & 1.13 & 20.00 \\
STOP                     & joint & Eq.~\eqref{eq:st} & sparsemax & 85.13{\scriptsize$\pm$0.24} & 25.95{\scriptsize$\pm$0.05} & 33.92 & 0.00 & 0.92 & 20.00 \\
\midrule
\multicolumn{10}{@{}l}{\emph{Shared-expert input}} \\
Eq.~\eqref{eq:st} (STOP) & joint & Eq.~\eqref{eq:st} & sparsemax & 85.13{\scriptsize$\pm$0.24} & 25.95{\scriptsize$\pm$0.05} & 33.92 & 0.00 & 0.92 & 20.00 \\
read $c$                 & joint & $c$ & sparsemax & 85.09{\scriptsize$\pm$0.24} & 25.97{\scriptsize$\pm$0.05} & 28.72 & 18.63 & 6.25 & 20.00 \\
read $P_{\mathrm{sh}}c$  & joint & $P_{\mathrm{sh}}c$ & sparsemax & 84.27{\scriptsize$\pm$0.18} & 25.71{\scriptsize$\pm$0.18} & 18.05 & 0.00 & 1.44 & 20.00 \\
\midrule
\multicolumn{10}{@{}l}{\emph{Basis, shared experts read $c$}} \\
joint orthonormal        & joint & $c$ & sparsemax & 85.09{\scriptsize$\pm$0.24} & 25.97{\scriptsize$\pm$0.05} & 28.72 & 18.63 & 6.25 & 20.00 \\
tied $W_tW_t^\top$       & per-task tied & $c$ & sparsemax & 83.96{\scriptsize$\pm$1.66} & 25.84{\scriptsize$\pm$0.08} & 32.83 & -- & -- & 16.27 \\
\bottomrule
\end{tabular}
\end{table}
Table~\ref{tab:ablation} has three groups. \emph{Components} crosses orthogonal task subspaces with sparse gating in a $2\times2$ design. \emph{Shared-expert input} replaces the input of Eq.~\eqref{eq:st} by $c$ or $P_{\mathrm{sh}}c$. \emph{Basis} replaces the joint basis by tied low-rank maps $W_tW_t^\top$ of the same rank $r_s+r_t$ for task $t$, and we compute their overlap on the orthonormalized $W_t$. Tied maps define no shared subspace, so the shared experts of both models in this group read $c$, and the joint-basis row repeats the row \emph{read $c$}. Cos.\ is the mean embedding cosine, and Overlap is the mean $\lVert Q_i^\top Q_j\rVert_F^2$ over task pairs. Out.\ measures the interference left outside the shared subspace, where Corollary~\ref{cor:total} rules it out per sample: it is the mean absolute contribution of the gradient components outside $\spanop(Q_{\mathrm{sh}})$ to the cosine of two task gradients and exists only for a joint basis. Per sample, it is the inner product of these components for two tasks, divided by the norms of the two gradients. For a mini-batch, the gradient of a task on the embedding tables sums the per-sample gradients on the rows that the samples look up, and Out.\ is the part of the inner product of two such gradients that the shared components $P_{\mathrm{sh}}\gamma_t$ of the per-sample gradients, summed in the same way, do not account for, again divided by the norms of the two gradients.

Every variant whose shared experts read all of $c$ and whose task views are unprojected or orthonormal improves AUC$_m$ over CGC. Sparse gating alone gains 0.53 points (84.77), orthogonal task subspaces alone gain 0.50 (84.74), and together they gain 0.89 (85.13), less than their sum, so their effects overlap in part. In STOP, sparse gating raises AUC$_m$ but not AP$_m$, which is highest for STOP-Soft (26.06 against 25.95). With sparse gating, the joint basis gains 0.85 (85.09) when the shared experts read $c$, and closing the remaining route through them with Eq.~\eqref{eq:st} raises the gain to 0.89 (STOP).

Two variants gain at most 0.03 points over CGC: one restricts what the shared experts read, and the other replaces the orthonormal views by non-orthonormal tied maps of the same rank. Shared experts that read $P_{\mathrm{sh}}c$ (84.27) have the gradient routes of Eq.~\eqref{eq:st} but lose the private coordinates of $c$. The tied maps $W_tW_t^\top$ (83.96) are not projections and rescale each task gradient by up to $\sigma_{\max}(W_t)^2$. In one seed, their AUC on hate collapses to 63.69, and without hate, their AUC$_m$ is still below that of STOP. On KuaiRand-1K, the accuracy gain therefore comes from the task-orthogonal projections (Section~\ref{subsec:subspaces}) combined with sparse gating: a reduced input alone, for the shared experts or through tied maps of the same rank, does not reproduce it, and Proposition~\ref{prop:rank-equiv} excludes added capacity as its source. On QK-Video, where sparse gating does not help, the task-orthogonal projections account for all of the gain over CGC (Table~\ref{tab:main-qk}). The only non-orthonormal control of the same rank, the tied maps, is unstable across seeds, and we have not tested an untied low-rank bottleneck, a fixed coordinate partition, or a frozen random basis.

Per sample, Out.\ verifies the implementation of Corollary~\ref{cor:total}, which holds by construction. With Eq.~\eqref{eq:st}, the components of the backpropagated gradients outside the shared subspace are orthogonal on every sample in both STOP and STOP-Soft (Out.\ is 0.00), whereas shared experts that read $c$ raise Out.\ to 18.63. The stop-gradient thus adds the guarantee without loss in AUC$_m$ (85.13 against 85.09). Shared experts that read $P_{\mathrm{sh}}c$ close the route as well but lose 0.86 points, so the shared experts need the private coordinates of $c$ in the forward pass, which the stop-gradient lets them keep. For mini-batches of 1024 samples, the training batch size, Out.\ tests whether the separation survives in the batched gradients of training, which the corollary does not cover: samples that look up the same row add their gradients on it, and these cross-sample terms are not confined to the shared subspace (Section~\ref{sec:limitations}). The separation largely survives. For STOP, Out.\ is 0.92 in mini-batches, only 7.5\% of the mean absolute cosine between the mini-batch gradients of two tasks (12.24), and it stays at 1.13 for STOP-Soft and at 1.44 with shared experts that read $P_{\mathrm{sh}}c$, whereas shared experts that read $c$ reach 6.25, or 60\% of the corresponding 10.37. The part that the shared components do not account for changes the sign of the mini-batch cosine, and thus whether two tasks conflict, for only 4.0\% of the task pairs and mini-batches in STOP, against 16.9\% for shared experts that read $c$.

In the basis group, the tied maps, which are neither orthonormal nor joint, fall below the joint basis (83.96 against 85.09 in AUC$_m$) and are unstable across seeds, so this group does not isolate the joint structure. Beyond orthonormal views, the joint basis adds a guarantee by construction. Per-task maps leave the amount they share uncontrolled. The overlap of the tied maps (16.27) is close to the value of about 16 expected for independent random subspaces of the same ranks ($ab/n$ for subspaces of ranks $a$ and $b$ in $\mathbb{R}^n$). Training thus does not separate the tied maps and spreads what they share over all directions. The joint basis instead fixes the dimension of the shared subspace to $r_s$ and places it in one designated subspace, whose complement is private to the tasks in the per-sample sense of Corollary~\ref{cor:total}. Only this structure defines the projector $P_{\mathrm{sh}}$ through which Eq.~\eqref{eq:st} and sparse gating govern the shared route, and with it the guarantee of Corollary~\ref{cor:total} and the shared rank as a design parameter (Section~\ref{subsec:rs}).

Cos.\ shows that STOP confines conflict without decorrelating the tasks. Its mean embedding cosine is higher than that of CGC (33.92 against 20.87), so the embedding gradients of its tasks agree more, and per sample their inner product lies entirely in the shared subspace. 

\subsection{Effect of the Shared Rank}
\label{subsec:rs}
\begin{figure}[t]
\centering
\includegraphics[width=0.75\textwidth]{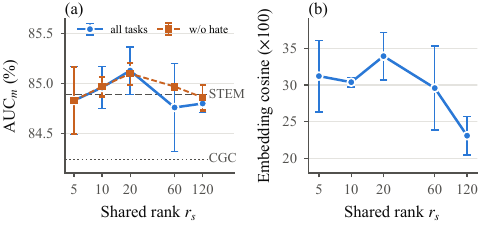}
\caption{Effect of the shared rank $r_s$ on KuaiRand-1K ($r_s$ on a log scale), mean and standard deviation over seeds: (a) AUC$_m$ (\%) over all tasks and without hate, with the AUC$_m$ of CGC and STEM for reference; (b) embedding cosine ($\times100$).}
\label{fig:rs}
\end{figure}
Corollary~\ref{cor:total} confines the per-sample cross-task conflict on the embeddings to the rank-$r_s$ shared subspace, so $r_s$ sets how many directions the tasks can share. Figure~\ref{fig:rs} varies $r_s$ from 5 to 120 at a fixed total rank $r_s+\sum_t r_t=Fd_e$, with the private ranks scaled proportionally. AUC$_m$ peaks at $r_s=20$ ($85.13\pm0.24$), the value also selected on the validation set. With too little sharing ($r_s=5$, 84.83), the shared experts can write to only five directions of the embeddings, and with too much ($r_s=120$, 84.80), every task keeps fewer private directions. Without hate, whose AUC varies most over seeds and drives the low mean at $r_s=60$ (84.76), AUC$_m$ rises from 84.83 at $r_s=5$ to 85.10 at $r_s=20$ and falls to 84.86 at $r_s=120$. AUC$_m$ exceeds that of CGC (84.24) at every $r_s$ and that of STEM (84.89) at $r_s=10$ and 20, and it stays within 0.13 points of STEM elsewhere. The mean embedding cosine also peaks at $r_s=20$ (33.92). It is near 30 at $r_s=5$, 10, and 60 and drops to 23.11 at $r_s=120$.

\subsection{Shared-Expert Routing per Task}
\label{subsec:routing}
\begin{table}[t]
\centering
\caption{Shared-expert routing of STOP per task, on KuaiRand-1K and QK-Video, averaged over three seeds: private rank of the task ($r_t$), fraction of positive labels (Pos., \%), fraction of test samples with zero weight on every shared expert (Zero), mean total gate weight on the shared experts with sparsemax (Shared, STOP) and with softmax (Shared$_{\mathrm{soft}}$, STOP-Soft), and gain in test AUC (\%) over STOP-Soft ($\Delta$AUC, computed before rounding).}
\label{tab:zero}
\begin{tabular*}{\textwidth}{@{\extracolsep{\fill}}lccccccccc@{}}
\toprule
 & \multicolumn{7}{c}{KuaiRand-1K ($r_s=20$)} & \multicolumn{2}{c}{QK-Video ($r_s=15$)} \\
\cmidrule(lr){2-8}\cmidrule(lr){9-10}
 & Click & Like & Hate & Comment & Forward & Long view & Profile & Click & Like \\
\midrule
$r_t$         & 160 & 50 & 40 & 40 & 40 & 160 & 50 & 80 & 385 \\
Pos.          & 37.93 & 1.51 & 0.17 & 0.25 & 0.08 & 26.35 & 1.79 & 33.33 & 2.10 \\
Zero          & 0.83 & 0.01 & 0.00 & 0.00 & 0.00 & 0.65 & 0.00 & 0.01 & 0.28 \\
Shared        & 0.05 & 0.81 & 1.00 & 1.00 & 0.99 & 0.11 & 0.94 & 0.99 & 0.63 \\
Shared$_{\mathrm{soft}}$ & 0.32 & 0.78 & 0.93 & 0.94 & 0.88 & 0.45 & 0.82 & 0.83 & 0.43 \\
$\Delta$AUC   & +0.01 & +0.07 & +1.78 & +0.52 & +0.40 & $-$0.06 & $-$0.01 & $-$0.01 & $-$0.06 \\
\bottomrule
\end{tabular*}
\end{table}
Sparse gating lets each task opt out of the shared experts, that is, assign exactly zero weight to all of them, on individual samples. On both datasets, the tasks that opt out are those with a large private rank (Table~\ref{tab:zero}). Sparse gating helps when these are the dense tasks, as on KuaiRand-1K, where the dense tasks leave the shared experts to the sparse ones and the AUC of the three rarest tasks rises by 0.40--1.78 points. It has no measurable effect on QK-Video, where the dense task has the smaller private rank and relies on the shared experts.

On KuaiRand-1K, the two tasks with the largest private rank (160), click and long view, opt out on 83\% and 65\% of the samples and place 0.05 and 0.11 of their weight on the shared experts, against 0.32 and 0.45 under softmax. How far they leave varies over seeds: click opts out on 66\% to more than 99\% of the samples, and long view on 7\% to more than 99\%. The five tasks with private rank 40 or 50 opt out on at most 1\% of the samples and place 0.81--1.00 of their weight on the shared experts, against 0.78--0.94 under softmax. Because click and long view are also the two dense tasks, rank and label density cannot be told apart on KuaiRand-1K. QK-Video separates them, since its selected ranks give the larger private rank to the sparse task. Like (2.10\% positives, $r_t=385$) opts out on 28\% of the samples, whereas click (33.33\% positives, $r_t=80$) opts out on 1\% and places 0.99 of its weight on the shared experts, against 0.83 under softmax. Across the rank configurations that we evaluated on QK-Video ($r_s$ between 10 and 20), like opts out on no sample at $r_t\le280$ and on 37\% of the samples at $r_t=390$.

Relative to softmax, sparse gating thus moves the shared weight of each task toward 0 or 1, and the shared experts are trained mainly by the tasks with a small private rank. On KuaiRand-1K, these are the sparse tasks. Sparse gating raises the AUC of hate (0.17\% positives) by 1.78 points, that of comment (0.25\%) by 0.52, and that of forward (0.08\%) by 0.40, and it changes the AUC of every other task by at most 0.07 points. This pattern is consistent with Eq.~\eqref{eq:shared_conflict}: under softmax, the dense tasks, whose many positive labels produce large gradients, keep a positive weight on every shared expert and compete with the sparse tasks for the parameters of these experts, whereas under sparsemax they reduce or remove this weight. Section~\ref{subsec:mechanism} tests this explanation. On QK-Video, the dense task stays with the shared experts, so sparse gating cannot keep its gradients out of them, and AUC$_m$ is 85.71 against 85.74 for STOP-Soft, a difference smaller than the standard deviation over seeds.
\subsection{Why Sparse Gating Helps}
\label{subsec:mechanism}
\begin{table}[t]
\centering
\caption{Gradient cuts on KuaiRand-1K. ``Cut $X$'' stops the gradient that the dense tasks (click and long view) send to $X$ and leaves the forward pass unchanged. AUC$_s$ is the mean test AUC (\%) over the five sparse tasks, AUC$_{s\setminus h}$ the same without hate, whose AUC varies most over seeds, Hate the test AUC (\%) of hate, and Shared the mean total gate weight of click / long view on the shared experts. Mean over three seeds.}
\label{tab:mechanism}
\begin{tabular}{@{}lccccc@{}}
\toprule
Variant & AUC$_m$ & AUC$_s$ & AUC$_{s\setminus h}$ & Hate & Shared \\
\midrule
STOP-Soft & 84.74 & 87.17 & 88.08 & 83.53 & 0.32/0.45 \\
\ + cut shared experts & 85.01 & 87.55 & 88.27 & 84.66 & 0.10/0.20 \\
\midrule
STOP & 85.13 & 87.72 & 88.32 & 85.31 & 0.05/0.11 \\
\ + cut shared experts & 85.05 & 87.62 & 88.23 & 85.17 & 0.00/0.00 \\
\ + cut embeddings & 84.99 & 87.53 & 88.24 & 84.68 & 0.07/0.13 \\
\ + cut shared subspace & 85.02 & 87.59 & 88.28 & 84.85 & 0.04/0.14 \\
\bottomrule
\end{tabular}
\end{table}
Two explanations fit the routing on KuaiRand-1K (Table~\ref{tab:zero}). The sparse tasks could benefit from transfer: the dense tasks update the embeddings, which the shared experts read. Alternatively, they could benefit from protection: sparse gating keeps the large gradients of the dense tasks out of the shared experts on which the sparse tasks depend. We separate the two with stop-gradients that cut one route of the two dense tasks, click and long view, and leave the forward pass and the parameters unchanged (Table~\ref{tab:mechanism}). Under \emph{cut shared experts}, the dense tasks mix the outputs of the shared experts but send them no gradient. Under \emph{cut embeddings}, they send no gradient to the embedding tables, and under \emph{cut shared subspace}, they write to the embeddings only within their private subspaces.

The results are consistent with protection. Because the AUC of hate varies over seeds by more than the cuts change it (standard deviation 1.31 for STOP), we base the comparison on AUC$_{s\setminus h}$, which excludes hate. In STOP-Soft, cutting the gradient of the dense tasks into the shared experts recovers most of the gain of sparse gating. The cut raises AUC$_{s\setminus h}$ from 88.08 to 88.27, close to STOP (88.32), and AUC$_m$ from 84.74 to 85.01, closing 0.27 of the 0.39 points to STOP, 0.16 of them on hate. The two dense tasks lose at most 0.02 points and lower their shared weight from 0.32 and 0.45 to 0.10 and 0.20, although their gates remain softmax gates. Applied to STOP itself, the same cut changes AUC$_{s\setminus h}$ by only $-0.09$ points, because sparse gating already provides this protection, and the dense tasks then leave the shared experts entirely. Removing the embedding updates of the dense tasks, in contrast, changes the sparse tasks little. AUC$_{s\setminus h}$ changes by $-0.08$ without writes to the embeddings and by $-0.04$ without writes to the shared subspace, and the dense tasks themselves lose at most 0.10 points. Hate is lower in all three cut variants of STOP, by 0.14 to 0.63 points. Table~\ref{tab:mechanism} reports means over three seeds only, and changes of 0.1 to 0.2 points in AUC$_{s\setminus h}$ are not clearly larger than its variation over seeds. These results are therefore consistent with sparse gating helping mainly by protecting the shared experts from the gradients of the dense tasks rather than by transferring information from them, but do not establish this mechanism. Sparse gating also learns which tasks to keep out, in line with their private ranks, whereas the stop-gradient requires the dense tasks to be specified in advance.

\section{Limitations}
\label{sec:limitations}
The separation of Proposition~\ref{prop:ortho}(ii) and Corollary~\ref{cor:total} is exact per sample. Within one sample, each field contributes its own embedding row, and because the bases mix the coordinates of different fields, the private cross-task terms cancel in the sum over all fields of $c$ rather than on each row separately. In a mini-batch, samples that look up the same row of a field, most often on low-cardinality fields, add their gradients on that row, and the resulting cross-sample terms, which involve only the coordinates of that field, are not confined to the shared subspace. Measured on mini-batches of the training batch size, the separation largely survives these terms, but not exactly: the part of the cross-task cosine that the shared subspace does not account for is 7.5\% of its magnitude for STOP, against 60\% when the shared experts read $c$, and it changes whether two tasks conflict for only 4.0\% of the task pairs and mini-batches (Section~\ref{subsec:ablation}).

\section{Conclusion}
\label{sec:conclusion}
STOP controls cross-task sharing in CGC through structure rather than by leaving it to training or duplicating embedding tables. With a joint orthonormal basis and a stop-gradient on the shared-expert input, the per-sample gradients that training applies to the embedding tables can conflict only within a shared subspace of rank $r_s$, and sparse gating lets each task opt out of the shared experts exactly. At almost the same parameter cost, STOP improved on CGC on both public datasets and matched it on the industrial dataset, and with 15--34\% of the parameters of STEM, it matched or exceeded STEM in mean AUC on all three datasets. On KuaiRand-1K, it gained 0.89 points of mean AUC over CGC, whereas a second PLE level gained 0.55 points with 18\% more parameters, and gradient cuts were consistent with sparse gating protecting the shared experts from the gradients of the dense tasks. On QK-Video, whose dense task relied on these experts, sparse gating did not help, so the gate is a design choice. The task-orthogonal projections were thus the source of gain common to both public datasets. Multi-block designs remain future work, since stacking blocks as in PLE would reopen the cross-task routes that STOP closes at the input block.

\section*{Impact Statement}

This paper presents work whose goal is to advance multi-task recommendation. Recommenders such as STOP are trained on logged interactions and optimized for engagement, which can amplify attention-capturing content and exposure biases, but multi-task models can also predict negative feedback, such as the hate task of KuaiRand-1K, and weight it in ranking. Our experiments use two public research datasets and a proprietary dataset, handled under its owner's data-governance policies and reported only as relative changes, and we release no user-level data.

\bibliographystyle{plainnat}
\bibliography{top_ple}

\newpage
\appendix

\section{Proofs and Implementation Details}
\label{app:proofs}

\subsection{Proofs}

\begin{proof}[Proof of Proposition~\ref{prop:rank-equiv}]
For any $W$, the branch applied to $Pc$ computes $W(Pc)=(WP)c$. Because $P$ is symmetric, the $i$-th row of $WP$ is $(Pw_i)^\top$, where $w_i^\top$ is the $i$-th row of $W$, so $\rowspace(WP)\subseteq\spanop(Q)$ and every function of the projected branch is realized under the constraint. Conversely, if $\rowspace(W')\subseteq\spanop(Q)$, then $W'=W'QQ^\top=W'P$, so the projected branch with weight $W'$ realizes the same map. Biases and the $\psi_j$ are unaffected.
\end{proof}

\begin{proof}[Proof of Proposition~\ref{prop:ortho}]
We have $\langle A_i^\top\tilde\delta_i,A_j^\top\tilde\delta_j\rangle=\tilde\delta_i^\top A_iA_j^\top\tilde\delta_j$. A bilinear form vanishes for all arguments if and only if its matrix is zero, so the term vanishes for all $\tilde\delta$ if and only if $A_iA_j^\top=0$, that is, every row of $A_i$ is orthogonal to every row of $A_j$. For $A_t=Q_t^\top$ with $Q_t=[Q_{\mathrm{sh}}\;Q_t^{\mathrm{p}}]$ and $i\neq j$, Eq.~\eqref{eq:structured_basis} gives $Q_i^\top Q_j=\begin{pmatrix}Q_{\mathrm{sh}}^\top Q_{\mathrm{sh}}&Q_{\mathrm{sh}}^\top Q_j^{\mathrm{p}}\\Q_i^{\mathrm{p}\top}Q_{\mathrm{sh}}&Q_i^{\mathrm{p}\top}Q_j^{\mathrm{p}}\end{pmatrix}=\begin{pmatrix}I_{r_s}&0\\0&0\end{pmatrix}$, an $(r_s+r_i)\times(r_s+r_j)$ block matrix. The same argument applied to the bilinear form $\tilde\delta_i^\top A_i(I-P_{\mathcal{S}})A_j^\top\tilde\delta_j$, using $(I-P_{\mathcal{S}})^\top(I-P_{\mathcal{S}})=I-P_{\mathcal{S}}$, gives the statement for a subspace $\mathcal{S}$. Finally, if $A_tA_t^\top=I$, then $\lVert A_t^\top\tilde\delta\rVert^2=\tilde\delta^\top A_tA_t^\top\tilde\delta=\lVert\tilde\delta\rVert^2$. For the projector, $\lVert P_t\tilde\delta\rVert^2=\tilde\delta^\top P_t\tilde\delta=\lVert\tilde\delta\rVert^2-\lVert(I-P_t)\tilde\delta\rVert^2\le\lVert\tilde\delta\rVert^2$, with equality if and only if $(I-P_t)\tilde\delta=0$, that is, $\tilde\delta\in\spanop(Q_t)$. Writing the view as $A_t=Q_t^\top$ or as $P_t=Q_tQ_t^\top$ does not change the cross-task term, since $P_iP_j=Q_i(Q_i^\top Q_j)Q_j^\top$.

For (ii), with $M=I$, $\pi_t$ is also the gradient of the private route on the embedding parameters of the sample. By symmetry of the projectors, $\langle\pi_i,\pi_j\rangle=\tilde\delta_i^\top P_iP_j\tilde\delta_j$, and $P_iP_j=P_{\mathrm{sh}}$ for $i\neq j$ by Eq.~\eqref{eq:pipj}. For the components outside the shared subspace, $(I-P_{\mathrm{sh}})\pi_t=P_t^{\mathrm{p}}\tilde\delta_t$ because $P_{\mathrm{sh}}P_t^{\mathrm{p}}=0$, and $\langle P_i^{\mathrm{p}}\tilde\delta_i,P_j^{\mathrm{p}}\tilde\delta_j\rangle=\tilde\delta_i^\top P_i^{\mathrm{p}}P_j^{\mathrm{p}}\tilde\delta_j=0$.
\end{proof}

\begin{proof}[Proof of Corollary~\ref{cor:total}]
The stop-gradient term has zero Jacobian, so $\partial u/\partial c=P_{\mathrm{sh}}$ and, by symmetry of $P_{\mathrm{sh}}$, the shared-expert route contributes $s_t=P_{\mathrm{sh}}\eta_t$. Since $P_tP_{\mathrm{sh}}=P_{\mathrm{sh}}$, we have $\gamma_t=P_t\tilde\delta_t+P_tP_{\mathrm{sh}}\eta_t=P_t\hat\delta_t$. Part (ii) of Proposition~\ref{prop:ortho} applied to $\hat\delta_t$ gives $\langle\gamma_i,\gamma_j\rangle=\hat\delta_i^\top P_{\mathrm{sh}}\hat\delta_j$ and $(I-P_{\mathrm{sh}})\gamma_t=P_t^{\mathrm{p}}\hat\delta_t=P_t^{\mathrm{p}}\tilde\delta_t$, because $P_t^{\mathrm{p}}P_{\mathrm{sh}}=0$. No step uses the gate weights.
\end{proof}

\subsection{Implementation Details}
\label{app:impl}
\paragraph{Architecture.} Each model uses the same architecture on both public datasets, apart from the embedding dimension, which is 16 on KuaiRand-1K and 32 on QK-Video. Every expert is an MLP with two hidden layers of width 512 and an output of width 512, and every task tower is an MLP with two hidden layers of widths 128 and 64. The experts and the hidden layers of the towers use LeakyReLU activations, and no model uses dropout. Every gate, in every model, is a single linear layer followed by its gating function (sparsemax for STOP and CGC\,+\,sparsemax, and softmax otherwise). CGC, PLE, STEM, and STOP use two shared experts and two experts per task in each level, and MMoE uses two experts shared by all tasks. Shared-Bottom uses a single expert MLP as its shared bottom, and Sluice uses one per task. Each single-task model is an MLP with the architecture of a task tower.

\paragraph{Training.} All models are trained with AdamW \citep{loshchilov2019decoupled}, with a batch size of 1024, a learning rate of $5\times10^{-4}$, and a weight decay of $10^{-4}$ on KuaiRand-1K, and a batch size of 4096, a learning rate of $10^{-3}$, and a weight decay of $2\times10^{-4}$ on QK-Video. Every model is trained for five epochs, and we keep the checkpoint with the lowest validation loss, averaged over tasks. These settings are shared by all models. On KuaiRand-1K, every model and variant is trained with three seeds, which set the initialization and the order of the training samples, and we report the mean and the standard deviation over seeds. On the industrial dataset, every model is trained with the same three seeds, and we report the mean relative change from the single-task models; because the dataset is private, we do not report standard deviations for it. On QK-Video, every model is trained with the same three seeds, and we report the mean and the standard deviation over seeds.

\paragraph{STOP.} The first block uses the joint orthonormalization of Eq.~\eqref{eq:structured_basis}. Under this basis, an orthogonality penalty is identically constant, so no penalty term is used. The shared-expert input of Eq.~\eqref{eq:st} is implemented as $P_{\mathrm{sh}}c+\operatorname{detach}(c-P_{\mathrm{sh}}c)$ on the embedding coordinates, so it adds no parameters and one subtraction per sample. STOP uses $r_s=20$ and private ranks $(160,50,40,40,40,160,50)$ on KuaiRand-1K, in the task order of Section~\ref{sec:experiments} (click, like, hate, comment, forward, long view, and profile enter), and $r_s=15$ and $(80,385)$ on QK-Video (click and like). On both datasets, $r_s+\sum_t r_t$ equals the embedding width $Fd_e$ (560 and 480). The hyperparameters specific to STOP, $r_s$ and the private ranks, were selected on the validation set, and the test set was used only for the final evaluation.

\paragraph{Gate warm-up.} The task gates of STOP are softmax gates for the first 1000 training steps on KuaiRand-1K and the first 2000 on QK-Video, and sparsemax gates afterwards. The variant CGC\,+\,sparsemax in Table~\ref{tab:ablation} uses the same warm-up, and STOP-Soft keeps softmax gates throughout. The tied control of Table~\ref{tab:ablation} gives task $t$ a map of rank $r_s+r_t$ with the ranks of STOP, so each task view has the same rank as in STOP.

\paragraph{Industrial dataset.} On the industrial dataset, all models use the same architecture, and the training settings and the ranks of STOP were selected on its validation set.

\begin{table*}[t]
\centering
\small
\caption{Standard deviation over the three seeds of the KuaiRand-1K results in Table~\ref{tab:main-kuai}, in AUC (top) and AP (bottom) points. Avg.\ is the standard deviation of the mean over tasks.}
\label{tab:kuai-std}
\setlength{\tabcolsep}{1pt}
\begin{tabular*}{\textwidth}{@{\extracolsep{\fill}}l*{8}{C{1.4cm}}@{}}
\toprule
Model & Click & Like & Hate & Comment & Forward & Long view & Profile & Avg. \\
\midrule
\multicolumn{9}{@{}l}{\emph{AUC}} \\
\midrule
Single-Task & 0.02 & 0.20 & 1.32 & 0.18 & 0.42 & 0.06 & 0.04 & 0.08 \\
\midrule
Shared-Bottom & 0.09 & 0.13 & 1.35 & 0.35 & 0.90 & 0.09 & 0.26 & 0.24 \\
MMoE        & 0.12 & 0.21 & 1.17 & 0.39 & 1.93 & 0.15 & 0.22 & 0.53 \\
Sluice      & 0.07 & 0.27 & 1.92 & 0.49 & 1.67 & 0.03 & 0.20 & 0.57 \\
CGC         & 0.05 & 0.33 & 1.36 & 0.47 & 1.35 & 0.13 & 0.43 & 0.34 \\
PLE         & 0.11 & 0.10 & 2.30 & 0.30 & 0.93 & 0.10 & 0.32 & 0.48 \\
STEM        & 0.14 & 0.06 & 1.76 & 0.29 & 0.25 & 0.13 & 0.10 & 0.22 \\
\midrule
STOP-Sparse        & 0.12 & 0.17 & 1.31 & 0.08 & 0.35 & 0.10 & 0.13 & 0.24 \\
STOP-Soft & 0.09 & 0.20 & 1.34 & 0.62 & 0.29 & 0.11 & 0.18 & 0.37 \\
\midrule
\multicolumn{9}{@{}l}{\emph{AP}} \\
\midrule
Single-Task & 0.02 & 0.35 & 0.04 & 0.08 & 0.44 & 0.14 & 0.03 & 0.13 \\
\midrule
Shared-Bottom & 0.14 & 0.03 & 0.06 & 0.77 & 0.12 & 0.19 & 0.23 & 0.09 \\
MMoE        & 0.27 & 0.32 & 0.08 & 0.80 & 0.17 & 0.38 & 0.25 & 0.17 \\
Sluice      & 0.11 & 1.15 & 0.05 & 0.78 & 0.35 & 0.14 & 0.19 & 0.35 \\
CGC         & 0.08 & 0.76 & 0.02 & 0.62 & 0.33 & 0.27 & 0.29 & 0.23 \\
PLE         & 0.13 & 0.75 & 0.04 & 0.55 & 0.36 & 0.22 & 0.12 & 0.16 \\
STEM        & 0.09 & 1.12 & 0.06 & 0.48 & 0.40 & 0.13 & 0.26 & 0.24 \\
\midrule
STOP-Sparse        & 0.13 & 0.05 & 0.03 & 0.64 & 0.16 & 0.19 & 0.14 & 0.05 \\
STOP-Soft & 0.17 & 0.17 & 0.12 & 0.38 & 0.09 & 0.15 & 0.24 & 0.06 \\
\bottomrule
\end{tabular*}
\end{table*}

\begin{table}[t]
\centering
\small
\setlength{\tabcolsep}{4pt}
\caption{Standard deviation over three seeds of the test AUC and AP (\%) on QK-Video (Table~\ref{tab:main-qk}). Avg.\ is the standard deviation of the mean over the two tasks.}
\label{tab:qk-std}
\begin{tabular}{lcccccc}
\toprule
 & \multicolumn{2}{c}{Click} & \multicolumn{2}{c}{Like} & \multicolumn{2}{c}{Avg.} \\
\cmidrule(lr){2-3}\cmidrule(lr){4-5}\cmidrule(lr){6-7}
Model & \emph{AUC} & \emph{AP} & \emph{AUC} & \emph{AP} & \emph{AUC} & \emph{AP} \\
\midrule
Single-Task   & 0.04 & 0.10 & 0.11 & 0.15 & 0.07 & 0.11 \\
\midrule
Shared-Bottom & 0.01 & 0.05 & 0.06 & 0.08 & 0.03 & 0.03 \\
MMoE          & 0.03 & 0.05 & 0.05 & 0.17 & 0.04 & 0.08 \\
Sluice        & 0.01 & 0.05 & 0.04 & 0.07 & 0.02 & 0.01 \\
CGC           & 0.03 & 0.05 & 0.04 & 0.31 & 0.02 & 0.16 \\
PLE           & 0.09 & 0.12 & 0.12 & 0.48 & 0.11 & 0.30 \\
STEM          & 0.02 & 0.05 & 0.06 & 0.07 & 0.04 & 0.01 \\
\midrule
STOP-Sparse          & 0.03 & 0.07 & 0.11 & 0.10 & 0.07 & 0.07 \\
STOP-Soft & 0.04 & 0.08 & 0.09 & 0.05 & 0.06 & 0.05 \\
\bottomrule
\end{tabular}
\end{table}

\end{document}